\documentclass[10pt]{article} 
\usepackage[preprint]{tmlr}

\usepackage{amsmath,amsfonts,bm}

\def\eqref#1{equation~\ref{#1}}

\def\1{\bm{1}}

\def\vone{{\bm{1}}}
\def\vmu{{\bm{\mu}}}

\def\ve{{\mathbf{e}}}

\def\vh{{\mathbf{h}}}

\def\vu{{\mathbf{u}}}
\def\vv{{\mathbf{v}}}
\def\vw{{\mathbf{w}}}
\def\vx{{\mathbf{x}}}

\def\vz{{\mathbf{z}}}

\def\mA{{\mathbf{A}}}
\def\mB{{\mathbf{B}}}

\def\mD{{\mathbf{D}}}
\def\mE{{\mathbf{E}}}

\def\mG{{\mathbf{G}}}

\def\mI{{\mathbf{I}}}

\def\mL{{\mathbf{L}}}
\def\mM{{\mathbf{M}}}
\def\mN{{\mathbf{N}}}

\def\mP{{\mathbf{P}}}
\def\mQ{{\mathbf{Q}}}

\def\mS{{\mathbf{S}}}

\def\mV{{\mathbf{V}}}
\def\mW{{\mathbf{W}}}
\def\mX{{\mathbf{X}}}
\def\mY{{\mathbf{Y}}}
\def\mZ{{\mathbf{Z}}}

\def\mLambda{{\bm{\Lambda}}}
\def\mSigma{{\bm{\Sigma}}}

\DeclareMathAlphabet{\mathsfit}{\encodingdefault}{\sfdefault}{m}{sl}
\SetMathAlphabet{\mathsfit}{bold}{\encodingdefault}{\sfdefault}{bx}{n}

\newcommand{\E}{\mathbb{E}}

\usepackage{hyperref}
\usepackage{url}

\usepackage{times}
\usepackage[utf8]{inputenc} 
\usepackage[T1]{fontenc}    
\usepackage{hyperref}       
\usepackage{url}            
\usepackage{booktabs}       
\usepackage{amsfonts}       
\usepackage{nicefrac}       
\usepackage{microtype}      
\usepackage{graphicx}
\usepackage{subcaption}
\usepackage{xcolor}         

\usepackage[table,dvipsnames]{xcolor}
\usepackage{makecell}

\usepackage{amsmath}
\usepackage{amssymb}
\usepackage{caption}
\usepackage{mathtools}
\usepackage{amsthm}
\usepackage{gensymb}
\usepackage{relsize}
\usepackage[capitalize,noabbrev]{cleveref}
\usepackage{wrapfig}
\usepackage{soul} 
\usepackage{paralist}  
\usepackage[most]{tcolorbox}
\usepackage{algorithm}
\usepackage{algorithmic}
\AtBeginEnvironment{algorithmic}{}
\usepackage{enumitem}
\usepackage{caption}\usepackage{array,colortbl}
\usepackage{calc}

\DeclareMathSymbol{\dv}{\mathord}{operators}{"3A}

\theoremstyle{plain}

\newtheorem{theorem}{Theorem}[section]
\newtheorem{boxedtheorem}[theorem]{Theorem}

\newtheorem{boxedcorollary}{Corollary}[theorem]

\tcolorboxenvironment{lemma}{
  colback=white,
  colframe=white,
  boxrule=0pt,
  before skip=2mm, 
  after skip=2mm, 
  left=2mm, right=2mm, top=2mm, bottom=2mm,
}

\tcolorboxenvironment{theorem}{
  colback=white,
  colframe=white,
  boxrule=0pt,
  before skip=2mm, 
  after skip=2mm, 
  left=2mm, right=2mm, top=2mm, bottom=2mm,
}

\tcolorboxenvironment{boxedtheorem}{
  colback=RoyalBlue!5!white,
  boxrule=0pt,
  arc=0.5mm,
  before skip=2mm, 
  after skip=4mm, 
  left=2mm, right=2mm, top=2mm, bottom=2mm,
}

\tcolorboxenvironment{boxedcorollary}{
  colback=RoyalBlue!5!white,
  colframe=RoyalBlue!5!white,
  boxrule=0pt,
  arc=0.5mm,
  before skip=3mm, 
  after skip=3mm, 
  left=2mm, right=2mm, top=2mm, bottom=2mm,
}

\theoremstyle{definition}
\newtheorem{definition}{Definition}[section]

\newcommand*\raiseup[1]{%
        \begingroup
        \setbox0\hbox{\scriptsize\strut #1}%
        \dimen0=\ht\strutbox
        \advance\dimen0 by -\ht0
        \divide\dimen0 by 2
        \leavevmode
        \raise\dimen0\box0
        \endgroup
}
\newcommand{\tpms}[1]{\raiseup{\scriptsize{\ensuremath{\,\pm\,}#1}}}
\newcommand{\better}[1]{#1}
\newcommand{\bts}{\ensuremath{_\text{BTS}\ }}
\newcommand{\btsnosp}{\ensuremath{_\text{BTS}}}
\renewcommand{\vec}[1]{\mathbf{#1}}

\definecolor{topone}{rgb}{0.3, 0.56, 0.09}
\definecolor{toptwo}{rgb}{0.024, 0.4, 0.678}
\definecolor{topthree}{rgb}{0.89, 0.459, 0.137}
\newcommand{\topone}[1]{\textcolor{topone}{\textbf{#1}}}
\newcommand{\toptwo}[1]{\textcolor{toptwo}{\textbf{#1}}}
\newcommand{\topthree}[1]{\textcolor{topthree}{\textbf{#1}}}

\newtcolorbox{emphbox}{colback=Aquamarine!5!white,colframe=Aquamarine!90!black}

\renewcommand{\cite}{\citep}

\definecolor{myblue}{RGB}{30, 60, 180}

\newtcolorbox{mytitlebox}[3][]
{
    enhanced,
    attach boxed title to top left={yshift=-3mm,yshifttext=-1mm,xshift=3mm},
    colback=#2!5!white,
    colframe=#2!50!black,
    boxrule=1pt,
    coltitle=black,
    colbacktitle=#2!20!white,
    fonttitle=\large,
    arc=0.2mm,
    left=2mm, right=2mm,
    boxed title style={size=small,colframe=#2!20!white},
    title=#3
}

\definecolor{tablebg}{rgb}{0.92, 0.94, 0.97}
\definecolor{tablebg_red}{rgb}{0.97, 0.92, 0.92}
\definecolor{tablebg_bts}{rgb}{0.94, 0.94, 0.96}
\definecolor{tablebg_avgrank}{rgb}{1.0, 0.94, 0.96}
\definecolor{tablebg_avgrank_bts}{rgb}{0.95, 0.89, 0.91}

\newcolumntype{R}{>{\centering\arraybackslash\columncolor{tablebg_avgrank}}c}

\title{
Revisiting Laplacian Position Encodings \\
for Node Classification with Graph Transformers
}

\author{\normalfont\setlength{\tabcolsep}{0pt}%
      \begin{tabular}{*{3}{>{\centering\arraybackslash}p{0.3333\textwidth}}}
      \textbf{Vinam Arora}\thanks{Equal contribution.} & \textbf{Divyansha Lachi}\footnotemark[1] & \textbf{Shivashriganesh P. Mahato} \\
      University of Pennsylvania & University of Pennsylvania & University of Pennsylvania \\
      Philadelphia, PA, USA & Philadelphia, PA, USA & Philadelphia, PA, USA \\
      \small\texttt{vinam@upenn.edu} & \small\texttt{div11@upenn.edu} & \small\texttt{smahato@upenn.edu} \\[0.1in]
      \textbf{Zihao Chen} & \textbf{Mehdi Azabou} & \textbf{Eva L. Dyer} \\
      University of Pennsylvania & Constellation & University of Pennsylvania \\
      Philadelphia, PA, USA & San Francisco, CA, USA & Philadelphia, PA, USA \\
      \small\texttt{zchen959@upenn.edu} & \small\texttt{mehdi@constellationlab.io} & \small\texttt{dyer1@upenn.edu}
      \end{tabular}}

\def\month{MM}  
\def\year{YYYY} 
\def\openreview{\url{https://openreview.net/forum?id=XXXX}} 

\begin{document}
\captionsetup{font=footnotesize}

\maketitle

\begin{abstract}
Graph transformers have emerged as powerful tools for modeling complex graph-structured data, offering the ability to capture long-range dependencies beyond the graph adjacency.
Yet their performance on node classification often lags behind message passing and spectral graph networks. 
Unlike these methods, graph transformers require additional mechanisms to inject structural information.
In this work, we focus on Laplacian position encodings, which use a subset of eigenvectors of the graph Laplacian to act as node-level position encodings.
Most existing approaches truncate the spectrum to a few of the lowest-frequency eigenvectors, and the question of which eigenvectors to use has received little attention.
We show that, for the task of node classification, it is possible to exploit a much broader spectrum of eigenvectors and achieve significant gains.
Building on this, we introduce \emph{Energy Spectral Density}, a principled metric that identifies which bands of the graph spectrum carry information useful for classification.
Guided by this metric, we propose \emph{Broaden the Spectrum (BTS)}, a streamlined method for selecting and utilizing a well-chosen subset of Laplacian eigenvectors.
Our results show that BTS improves three graph transformer backbones on a wide range of node classification benchmarks, elevating even vanilla transformers to be competitive with recent models.
Overall, our findings highlight eigenvector selection in Laplacian position encodings as a key, and largely untapped, avenue for improving graph transformers on node classification.
\end{abstract}

\section{Introduction}

Graph transformers provide a flexible framework for modeling graph-structured data, with global receptive fields that can capture interactions beyond the reach of local message passing \citep{hoang2024survey}. 
This flexibility has made them appealing and performant for graph-level tasks such as molecular property prediction and long-range dependency modeling, where message-passing Graph Neural Networks (GNNs) often struggle with phenomena like oversquashing and oversmoothing \cite{topping2022oversquashing, rusch2023surveyoversmoothinggraphneural}. 
Despite these successes, effectively leveraging the expressive capacity of graph transformers for node classification remains an open challenge, with their performance often lagging behind both message-passing and spectral methods \cite{luo2024classicgnnsstrongbaselines, bo2023surveyspectralgraphneural}.

We posit that a central reason for this lag lies in how graph transformers incorporate information about the graph topology. 
Unlike GNNs, which propagate information directly along edges, transformers rely on additional mechanisms to encode structure such as position encodings or structural attention biases.
Laplacian position encodings (LPEs) \cite{dwivedi2020generalization} were among the earliest approaches for graph transformers, but structural attention biases became more prominent due to their stronger empirical performance \cite{hoang2024survey}. We argue that LPEs have more potential than these early results suggest, and that a key limitation lies in which eigenvectors are used, a choice that has received little attention.



Most existing models truncate the Laplacian spectrum to a few lowest-frequency components (see \cref{tab:k_in_lit}). Heuristics such as fixed low-high splits have also been explored \cite{kim2022pure}, but their effectiveness varies with the nature of the graphs themselves.
These heuristics are data-agnostic, i.e., they keep the same part of the spectrum regardless of the nature of the graph under consideration.
However, the part of the spectrum that carries class information changes with the graph: in homophilic graphs, neighboring nodes tend to share labels, a signal carried by low-frequency eigenvectors, whereas in heterophilic graphs, they often have different labels, a signal carried by high-frequency eigenvectors. In contrast, the spectral GNN literature has demonstrated the advantages of \textit{adaptive} frequency selection, combining high- and low-frequency operations based on the task \cite{sun2022improving, bo2021beyond, dong2021adagnn}.

Motivated by this, we revisit the design of LPEs for graph transformers.
We first show that a graph transformer can use far more eigenvectors than is common once the encodings are row-normalized, but that using all of them hurts performance (\cref{sec:motivation}), which raises the question of which eigenvectors to keep.

Instead of relying on fixed band truncations, we ask which parts of the spectrum actually carry task-relevant information. 
Since position encodings guide the attention mechanism in transformers, we first study an analytical problem that reveals the structure of optimal attention matrices for node classification. 
Building on this, we derive a principled ranking of Laplacian eigenvectors, identifying the components that position encodings should retain to approximate the optimal attention patterns. Our insight is that, using the \emph{Energy Spectral Density} (ESD,~\cref{def:esd}) of the class labels, we can easily rank the Laplacian eigenvectors based on their importance for node classification.

Finally, we translate these insights into a method: \emph{Broaden the Spectrum (BTS)}. 
Empirically, BTS yields consistent gains across homophilic, heterophilic, and long-range benchmarks. Notably, BTS elevates even a vanilla GT from the lowest rank to 7th (out of 16) and moves GraphGPS \cite{rampavsek2022recipe} from 9th to 1st place, outperforming more recent and complex architectures. Our results reveal that a primary bottleneck for LPE-based graph transformers in node classification has been the under-utilization of the graph spectrum.


\textbf{Our contributions are as follows:}

\begin{itemize}[leftmargin=7mm,itemsep=0.5mm,topsep=1mm]
\item We bring to light simple yet consistently effective modifications to the input encoders of popular graph transformer backbones that enable utilization of a broader spectrum of Laplacian eigenvectors.


\item We introduce the notion of \emph{Energy Spectral Density} of class labels as a way to visualize and identify which bands of the graph spectrum would be most useful for node classification. We combine this metric with our encoder modifications into {\em Broaden the Spectrum (BTS)}, an architecture-agnostic and data-driven method for selecting and utilizing LPEs for node classification. 

 
\item We demonstrate that including a broad and well-chosen spectrum of eigenvectors leads to significant gains in node classification performance of \textit{existing} graph transformers, and show that simple LPE-based transformers are competitive with more recent methods.
\end{itemize}

\section{Why should we broaden the spectrum?}
\label{sec:motivation}

Self-attention is permutation-equivariant, so a graph transformer needs positional information to make use of the graph structure.  
Laplacian position encodings (LPEs) are a common choice for this \cite{dwivedi2020generalization, hoang2024survey}, and are a natural extension of the Fourier basis used in other domains \cite{vaswani2017,dosovitskiy2021imageworth16x16words,nie2023timeseriesworth64}. We define them as follows:

\medskip
\begin{definition}[Laplacian Position Encodings]
\label{def:lap_pos_enc}
Let $\mathcal{G} = (\mathcal{V}, \mathcal{E})$ be an undirected graph with $|\mathcal{V}| = n$ nodes, adjacency matrix $\mA_{\mathcal{G}}$, and degree matrix $\mD$.
The normalized graph Laplacian is $\mL = \mI - \mD^{-1/2} \mA_{\mathcal{G}} \mD^{-1/2}$.
Let $\mL = \mV \mLambda \mV^\top$ be its eigendecomposition with eigenvalues ordered as $\lambda_1 \leq \cdots \leq \lambda_n$.  
The \emph{Laplacian position encodings} are defined as the matrix $\mX_\text{pos} \in \mathbb{R}^{n \times k}$ formed by selecting any $k$ Laplacian eigenvectors.  

\end{definition}

\begin{figure}
    \centering
    \includegraphics[width=\textwidth]{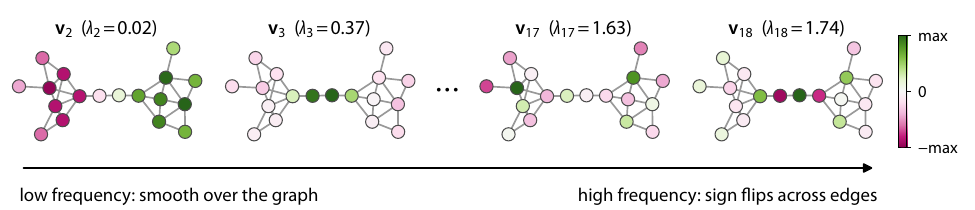}
    \caption{Laplacian eigenvectors of a small graph, ordered by eigenvalue. The color of a node is the value of the eigenvector at that node. Low-frequency eigenvectors are smooth over the graph, and high-frequency eigenvectors change sign across edges.}
    \label{fig:eigvecs}
\end{figure}

\paragraph{Eigenvectors as frequencies.} The eigenvalue $\lambda_i$ acts as the frequency of its eigenvector $\vv_i$, since it measures how much $\vv_i$ changes across the edges of the graph:
\begin{equation}
\lambda_i = \vv_i^\top \mL \vv_i = \sum_{(u,v) \in \mathcal{E}} \left( \frac{(\vv_i)_u}{\sqrt{d_u}} - \frac{(\vv_i)_v}{\sqrt{d_v}} \right)^2,
\end{equation}
where $d_u$ is the degree of node $u$.
\cref{fig:eigvecs} shows a few eigenvectors of a small graph.
The eigenvectors with small eigenvalues change slowly from one node to its neighbors and describe the global structure of the graph, such as its two communities.
The eigenvectors with large eigenvalues take opposite signs on neighboring nodes and describe local structure.
We refer to these as low-frequency and high-frequency eigenvectors, respectively.

\begin{wraptable}{r}{0.38\textwidth}
\vspace{-1em} 
\caption{Maximum number of eigenvectors ($k_{\text{max}}$) used by recent graph transformer models, based on publicly available code.}
\vspace{-2mm}
\label{tab:k_in_lit}
\centering
\resizebox{0.32\textwidth}{!}{
\begin{tabular}{lc}
\toprule
Model & $k_\text{max}$ \\
\midrule
NAGphormer \cite{chen2023nagphormer} & 15 \\
GraphGPS \cite{rampavsek2022recipe} & 10 \\
SAN \cite{kreuzer2021rethinking} & 10 \\
GT \cite{dwivedi2020generalization} & 10 \\
UGT \cite{lee2024transitivity} & 10 \\
Exphormer \cite{shirzad2023exphormer} & 10 \\
\bottomrule
\end{tabular}
}
\vspace{-6mm}
\end{wraptable}

\paragraph{Low-frequency truncation.}
Most LPE-based graph transformers truncate the spectrum to a small number ($k \approx 10$) of the lowest-frequency eigenvectors (\cref{tab:k_in_lit}).
This assumes that the smooth, global structure of the graph is enough for node classification.
However, class labels can also vary at a finer scale, as in heterophilic graphs, where neighboring nodes often have different labels. Such a signal lies in the high-frequency eigenvectors.
This is consistent with the spectral GNN literature, where high-frequency signals have been shown to be effective for heterophily (\cref{sec:related_work}), whereas low-frequency ones tend to oversmooth node representations.

\subsection{Motivating experiments}
\label{sec:initial_experiments}
\label{sec:bts1}

\begin{wrapfigure}{r}{0.38\textwidth}
\centering
\includegraphics[width=0.38\textwidth]{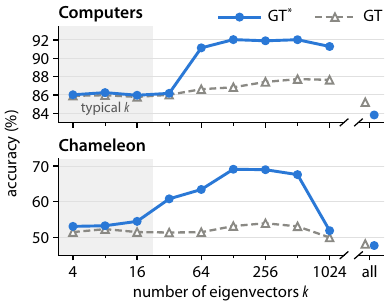}
\caption{
Classification accuracy of GT and GT$^*$ as we increase the number of low-frequency eigenvectors $k$ in the position encodings. The gray band marks the values of $k$ used in prior work (\cref{tab:k_in_lit}). The rightmost points (``all'') use all available eigenvectors.
}
\vspace{-4mm}
\label{fig:k_ablation}
\end{wrapfigure}
We then ask a natural question: can we improve the performance of standard graph transformers by simply increasing the number of \emph{low-frequency} eigenvectors used?
We study this question using the standard GT model \mbox{\citep{dwivedi2020generalization}}, which concatenates node features 
$\mX_\text{node} \in \mathbb{R}^{n \times d}$ and position encodings $\mX_\text{pos} \in \mathbb{R}^{n \times k}$. These are projected via a linear layer to form node-level tokens, which are then processed by a vanilla transformer:
\begin{align*}
\mY_\text{GT} = \text{Transformer}\bigl((\mX_\text{node} \,\Vert\, \mX_\text{pos})\,\mW_\text{in}\bigr)\,\mW_\text{out},
\end{align*}
where $\Vert$ denotes concatenation along the feature dimension and $\mX_\text{pos} = \mV_{:,:k}$ contains the $k$ lowest-frequency eigenvectors.


As shown in \cref{fig:k_ablation}, simply increasing $k$ does not improve GT.
We believe this happens because the position encodings are much smaller in magnitude than the node features.
Since every eigenvector has unit norm, the rows of $\mX_\text{pos}$ have an average squared norm of $k/n$, which is small when $k \ll n$.
After concatenation with the node features, values this small have little effect on the tokens, and the linear layer $\mW_\text{in}$ does not learn to compensate for it.

A simple fix is to normalize each row of $\mX_\text{pos}$ to unit $\ell_2$ norm. We denote this model as GT$^*$:
\begin{align*}
\mY_{\text{GT$^*$}} = \text{Transformer}\bigl((\mX_\text{node} \,\Vert\, \text{norm}(\mX_\text{pos}))\,\mW_\text{in}\bigr)\,\mW_\text{out}.
\end{align*}
With this change, GT$^*$ is able to use a much larger $k$ (\cref{fig:k_ablation}).
Since adding eigenvectors without normalization gives almost no benefit, we suspect this is why prior work has mostly kept $k$ small.
%
%
We also note that these gains do not continue up to the full spectrum.
When using \emph{all} eigenvectors, the performance of both GT and GT$^*$ drops (\cref{fig:k_ablation}), and we see the same with other architectures in \cref{app:ablaions}.

\vspace{1mm}
\begin{mytitlebox}{Green}{Conclusions}
\begin{enumerate}[leftmargin=5mm,itemsep=0.5mm,topsep=0mm]
\item Standard graph transformers \emph{can} significantly benefit from higher-frequency Laplacian eigenvectors, provided they are normalized appropriately.
\item While using more of the graph spectrum is beneficial to some extent, indiscriminately including all eigenvectors harms generalization.
\end{enumerate}
\end{mytitlebox}
\vspace{1mm}

\section{A principled approach for selecting Laplacian eigenvectors}
\label{sec:theory}


The experiments in \cref{sec:initial_experiments} showed that graph transformers can indeed benefit from a larger set of eigenvectors, but using all eigenvectors hurts performance.
In those experiments we only changed the cutoff $k$ and always kept the $k$ lowest-frequency eigenvectors.
However, the eigenvectors that help node classification need not be the first (lowest-frequency) $k$, and for labels that vary at a finer scale we should expect some of them to lie in the mid- and high-frequency bands.
We would therefore like to select $k$ eigenvectors from anywhere in the spectrum, which we frame as the following problem:

\begin{mytitlebox}{Gray}{}
\textbf{Eigenvector selection problem:} Given a set of Laplacian eigenvectors, can we efficiently identify the $k$ most informative ones for node classification?
\end{mytitlebox}



\paragraph{Analysis approach.} 
In a graph transformer, nodes interact through attention, and the position encodings are the only part of the input tokens that directly informs the model about the graph's structure.
We therefore call a set of eigenvectors \textit{informative} if it lets the model learn the attention matrices that node classification needs.
The attention operation is defined as:
\begin{equation}
\text{Attn}(\mX) = \mA\mX\mW_V^\top,\quad
\mA = \operatorname{softmax}\left(\mX\mW_Q^\top \mW_K\mX^\top / \sqrt{d}\right),
\label{eq:attn}
\end{equation}
where $\mX \in \mathbb{R}^{n \times d}$ are the input tokens and $\mW_Q$, $\mW_K$, and $\mW_V$ are learnable weights.
The attention matrix $\mA$ depends on $\mX$ through a softmax, which makes it hard to analyze directly, so we split our analysis into two steps.
First, in \cref{sec:optimal_attn}, we treat $\mA$ as a free variable, constrained only to be row-stochastic, and show that the best attention matrices have a \emph{class-wise block structure}.
Then, in \cref{sec:eig_selection_theory}, we compute $\mA$ from the position encodings with a softmax, $\mA = \operatorname{softmax}(\mX_\text{pos}\mW\mX_\text{pos}^\top)$, and bound how well the logits of $\mA$ can approximate a class-wise block structure for a given set of $k$ eigenvectors, which gives us a principled selection rule.

\subsection{Understanding optimal attention matrices for node classification}
\label{sec:optimal_attn}

Here we ask what form an attention matrix $\mA$ should take so that the latents $\mZ := \mA\mX$ are easy to classify.
Intuitively, nodes of the same class should have similar attention patterns, so that their latents end up close together.
To make this analysis tractable, instead of computing $\mA$ as a softmax over the dot products of queries and keys, we directly optimize its entries, while retaining the row-stochasticity constraint imposed by the softmax.
That is, we let $\mA$ be any matrix in the set
\[
\mathcal{S} := \{\mA \in \mathbb{R}^{n \times n} : A_{ij} \ge 0 \text{ for all } i, j \text{ and } \mA\vone = \vone\}.
\]

Although node classification is performed on a fixed graph with a fixed feature matrix $\mX$, the optimal attention matrix for a particular $\mX$ may depend heavily on the features of individual nodes.
For example, if one node has features that are particularly representative of its class, it may be advantageous for all nodes of that class to attend exclusively to it.
Which node plays this role, however, may change with the particular realization of the node features.
Since our goal is to understand what information the position encodings should capture, we seek attention patterns that remain useful across different realizations of the node features on the same labeled graph.
We therefore keep the graph and its class assignments fixed and model the variation in node features within each class.

Let $y_i \in \{1, \ldots, c\}$ be the class of node $i$, and \mbox{$\mY \in \{0, 1\}^{n \times c}$} the one-hot class assignment matrix.
We assume that the node features $\vx_i$ are drawn independently, with $\vx_i \sim \mathcal{D}_{y_i}$, where $\mathcal{D}_l$ denotes the feature distribution of class $l$.
We further assume that each class distribution has a nonsingular covariance matrix and that at least two classes have distinct means.

To measure how easy the latents are to classify, we apply a linear classifier $\mW_C \in \mathbb{R}^{c \times d}$ to $\mZ$ just after the attention operation and compute its cross-entropy loss:
\begin{equation}
\label{eq:classification_loss}
\mathcal{L}_{\text{Xent}}(\mA, \mW_C) = \sum_{i=1}^n \ell(\mW_C(\mA\mX)_i,\, y_i),
\qquad
\ell(\vu, y) = -u_y + \log\sum_{l=1}^c e^{u_l}.
\end{equation}
Since $\mX$ is random, we study the minimizer of the expected loss over $\mathcal{S} \times \mathbb{R}^{c \times d}$:
\begin{equation}
\label{eq:pop_loss}
F(\mA, \mW_C) = \mathbb{E}_{\mX}\left[\mathcal{L}_{\text{Xent}}(\mA, \mW_C)\right].
\end{equation}
\begin{boxedtheorem}[Optimal attention has \textbf{class-wise block structure}]
\label{theorem:class_wise_block_form}
Under the data model above, the following hold.
\begin{enumerate}[label=(\roman*), leftmargin=*, nosep]
\item For all $\mA \in \mathcal{S}$ and $\mW_C \in \mathbb{R}^{c \times d}$, the matrix $\mY\mM_A\mY^\top$ is in $\mathcal{S}$ and
\[
F(\mY\mM_A\mY^\top, \mW_C) \le F(\mA, \mW_C),
\]
where $\mM_A \in \mathbb{R}^{c \times c}$ is a matrix with entry $(l, m)$ equal to the mean of $A_{ij}$ over all node pairs with $y_i = l$ and $y_j = m$. Precisely, $\mM_A := (\mY^\top\mY)^{-1}\mY^\top\mA\mY(\mY^\top\mY)^{-1}$.
\vspace{2mm}
\item Every minimizer $(\mA^*, \mW_C^*)$ of $F$ over $\mathcal{S} \times \mathbb{R}^{c \times d}$ satisfies $\mA^* = \mY\mM\mY^\top$ for some $\mM \in \mathbb{R}^{c \times c}$.
\end{enumerate}
\end{boxedtheorem}

Theorem~\ref{theorem:class_wise_block_form} (proof in Appendix~\ref{proof:class_wise_block_form}) says that every optimal attention matrix has the form $\mY\mM\mY^\top$, which can be understood to have a class-wise block structure.
Note that entry $(i, j)$ of $\mY\mM\mY^\top$ is $M_{y_i y_j}$, which depends only on the classes of nodes $i$ and $j$.
If we sort the nodes by class, this matrix is thus constant on each block,
\[
\mY\mM\mY^\top =
\begin{bmatrix}
M_{11}\vone_{n_1}\vone_{n_1}^\top & \cdots & M_{1c}\vone_{n_1}\vone_{n_c}^\top \\
\vdots & \ddots & \vdots \\
M_{c1}\vone_{n_c}\vone_{n_1}^\top & \cdots & M_{cc}\vone_{n_c}\vone_{n_c}^\top
\end{bmatrix},
\]
where $n_l$ is the number of nodes in class $l$ and $\vone_{n_l}$ is the all-ones vector of length $n_l$. Block $(l, m)$ is an $n_l \times n_m$ matrix with all entries equal to $M_{lm}$.
We call this a \emph{class-wise block structure}.

\begin{figure*}[t]
\centering
\includegraphics[width=0.9\textwidth]{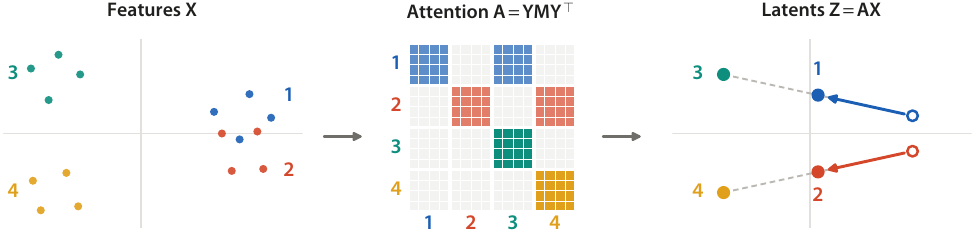}
\vspace{-1mm}
\caption{\footnotesize \textbf{Effect of class-wise block attention on node representations.}
\textit{Left.} Each point represents one of 16 nodes in a two-dimensional feature space. The four colors correspond to class labels 1--4.
\textit{Center.} Rows and columns of the attention matrix $\mA$ are ordered by node class. The weight $A_{ij}$ that node $i$ assigns to node $j$ depends only on their classes.
Here, each node in class 1 attends uniformly to nodes in classes 1 and 3, and each node in class 2 to nodes in classes 2 and 4.
\textit{Right.} Nodes in the same class have identical rows in $\mA$ and thus share a single representation (filled circle).
The representations of classes 1 and 2 are farther apart than their original feature means (open circles).}
\label{fig:block_intuition}
\end{figure*}

We can understand this result intuitively.
A linear classifier does best when the latents of each class are tightly clustered \textit{and} the clusters of different classes are far apart.
With $\mA = \mY\mM\mY^\top$, each class collapses to a single point, and the latent of node $i$ is $\vz_i = \sum_{m} n_m M_{y_i m}\,\bar{\vx}_m$, where $\bar{\vx}_m$ is the mean of the features of class $m$.
Because $\mY\mM\mY^\top$ is in $\mathcal{S}$, the weights $n_m M_{lm}$ are nonnegative and sum to one over $m$, and the point of class $l$ is therefore a weighted average of the class means.
The diagonal entry $M_{ll}$ sets the weight on the class's own mean, and the off-diagonal entries move the point toward the means of other classes.
This helps when two classes have similar means, because one of them can move toward a third class, which puts the two points further apart.
In \cref{fig:block_intuition}, for example, classes 1 and 2 move apart by moving toward classes 3 and 4.

\subsection{Eigenvectors for approximating block attention}
\label{sec:eig_selection_theory}


\cref{theorem:class_wise_block_form} tells us which attention matrices we want, but not whether a transformer can form them.
A transformer cannot choose $\mA$ freely: it computes $\mA$ from its input tokens, so the eigenvectors we give it limit which attention matrices it can reach.
We therefore ask which $k$ eigenvectors let $\mA$ best approximate a class-wise block structure.

To isolate the role of the eigenvectors, we compute the attention matrix from the position encodings alone, as $\mA = \operatorname{softmax}(\mX_\text{pos}\mW\mX_\text{pos}^\top)$, with the softmax applied to each row.
Here $\mX_\text{pos} = \mV_{\mathcal{I}} \in \mathbb{R}^{n \times k}$, where the columns $\vv_1, \ldots, \vv_n$ of $\mV \in \mathbb{R}^{n \times n}$ are the Laplacian eigenvectors, $\mathcal{I} \subseteq \{1, \ldots, n\}$ is the set of the $k$ selected indices, and $\mV_{\mathcal{I}}$ keeps only the columns of $\mV$ in $\mathcal{I}$.
The learnable matrix $\mW \in \mathbb{R}^{k \times k}$ combines the query and key weights in \cref{eq:attn}.

For $\mA$ to have block structure, the logits $\mX_\text{pos}\mW\mX_\text{pos}^\top$ should have the form $\mY\mB\mY^\top$ for some $\mB \in \mathbb{R}^{c \times c}$.
So we ask which eigenvectors let the logits best approximate a matrix of this form.
We have to choose the eigenvectors before we train the model, when we do not yet know which $\mB$ training will demand.
We therefore cannot tailor them to one particular block structure, and instead want them to be able to approximate \emph{any} block structure.
Hence, we measure the worst-case error over all $\mB$ with $\|\mB\|_2 \le \beta$.
We compare it to the error with no eigenvectors selected, where all logits are zero and attention is uniform.


\begin{theorem}[Relative error of the attention logits]
\label{theorem:eig_selection}
For a set $\mathcal{I}$ of selected eigenvectors and $\beta > 0$, let
\[
\Delta(\mathcal{I}) \;:=\; \sup_{\|\mB\|_2 \le \beta}\;\inf_{\mW}\;\bigl\|\mV_{\mathcal{I}}\mW\mV_{\mathcal{I}}^\top - \mY\mB\mY^\top\bigr\|_F
\]
be the worst-case error in the logits, so that $\Delta(\emptyset)$ is this error with no eigenvectors selected. Let $\mE_{\mathcal{I}} := \mY - \mV_{\mathcal{I}}\mV_{\mathcal{I}}^\top\mY$ be the part of $\mY$ that the selected eigenvectors do not capture. Then
\[
\sqrt{\frac{n_{\min}}{\sum_l n_l^2}}\;\|\mE_{\mathcal{I}}\|_F
\;\;\le\;\;
\frac{\Delta(\mathcal{I})}{\Delta(\emptyset)}
\;\;\le\;\;
\sqrt{\frac{2\,n_{\max}}{\sum_l n_l^2}}\;\|\mE_{\mathcal{I}}\|_F,
\]
where $n_{\min}$ and $n_{\max}$ are the sizes of the smallest and largest class.
\end{theorem}


The proof is in Appendix~\ref{proof:eig_selection}.
For balanced classes, $n_l = n/c$ for all classes, and the theorem reads
\[
\|\mE_{\mathcal{I}}\|_F/\sqrt{n} \;\le\; \Delta(\mathcal{I})/\Delta(\emptyset) \;\le\; \sqrt{2}\,\|\mE_{\mathcal{I}}\|_F/\sqrt{n}.
\]
Since the eigenvectors are orthonormal, $\|\mE_{\mathcal{I}}\|_F^2 = \sum_{i \notin \mathcal{I}} \|\vv_i^\top\mY\|_2^2$, which is the label energy in the eigenvectors that were not selected.
The total label energy is $\|\mY\|_F^2 = n$, so $\|\mE_{\mathcal{I}}\|_F^2/n$ is the fraction of it that the selected eigenvectors do not capture.
This fraction determines the worst-case error in the logits up to a factor of $\sqrt{2}$.

\begin{boxedcorollary}[\textbf{Label alignment based eigenvector selection}]
\label{corollary:eig_selection}
Among all $k$-sized eigenvector subsets, the selector that chooses the $k$ eigenvectors with the largest label alignment $\|\vv_i^\top \mY\|_2^2$ minimizes the upper bound in Theorem~\ref{theorem:eig_selection}. Its worst-case error $\Delta$ is at most $\sqrt{2 n_{\max}/n_{\min}}$ times the smallest $\Delta$ of any $k$-sized subset.
\end{boxedcorollary}

The same result holds when only some of the eigenvectors are available, with the subsets restricted to the available ones.


\subsection{The Energy Spectral Density of labels}
\cref{corollary:eig_selection} (see Appendix~\ref{proof:eig_selection_corollary} for the proof) tells us to choose the eigenvectors that are most aligned with the class labels. This motivates us to define the Energy Spectral Density (ESD) of class labels.

\begin{definition}[Energy Spectral Density (ESD) of class labels]
\label{def:esd}
Given the Laplacian eigenvectors $\mV\in\mathbb{R}^{n \times n}$ and the one-hot class-indicator matrix $\mY \in \{0,1\}^{n \times c}$, let $\vv_i$ denote the $i^\text{th}$ eigenvector. We define the class-label ESD as:
\vspace{-1mm}
\begin{equation*}
\text{ESD}_i = \frac{\|\vv_i ^T\mY\|_2^2}{ \sum_{m=1}^{n}\|\vv_m^T\mY\|_2^2},\ i=1, \ldots, n
\end{equation*}
\end{definition}

The denominator equals $\|\mY\|_F^2 = n$, so the ESD sums to one, and the uncaptured fraction $\|\mE_{\mathcal{I}}\|_F^2/n$ is the sum of $\text{ESD}_i$ over the eigenvectors that were not selected.
Choosing the $k$ eigenvectors with the largest ESD therefore makes this fraction as small as possible.

\begin{figure*}[t]
\centering
\includegraphics[width=\textwidth]{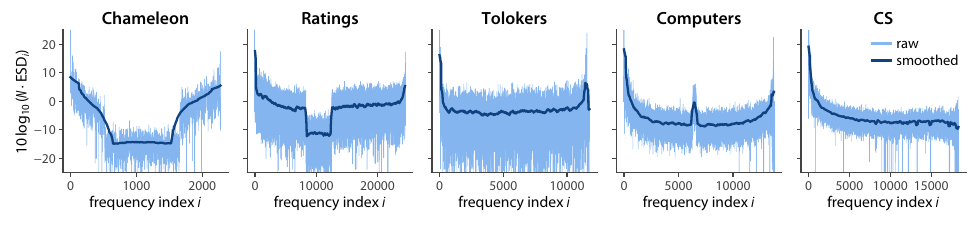}
\vspace{-2mm}
\caption{\footnotesize {\bf Energy spectral density (ESD) of the class labels across the Laplacian spectrum for real-world graphs.} Peaks in mid- and high-frequency regions indicate that class-relevant signals are not confined to the low end of the spectrum. Refer to \cref{fig:esd_all_datasets} in the appendix for all datasets.}
\label{fig:sed}
\end{figure*}

In addition to guiding the selection of eigenvectors, ESD can also be seen as a visualization tool for understanding how the class signal's energy is spread over the graph spectrum. 
We visualize the ESD of several real graphs in \cref{fig:sed}, where we observe that very few real datasets exhibit ESD in only the lowest frequencies (e.g., CS). 
Most graphs exhibit high energy in both lower and higher frequency bands of the spectrum (Chameleon, Ratings), with some degree of skew towards one of the bands. Some graphs even have high energy in the mid-frequency band (Computers).
Such heterogeneous patterns cannot be captured by simple heuristics like low-frequency truncation or low-high splits; they require a data-driven selection criterion.

\section{Method}
\label{sec:methods}

In this section, we compile our findings from our initial experiments (\cref{sec:motivation}) and theoretical analysis (\cref{sec:theory}) into a principled approach for selecting and utilizing informative Laplacian eigenvectors. We call our approach \emph{Broaden the Spectrum} (BTS).

\textbf{Eigenvector Selection:}
Following our theoretical analysis in \cref{sec:theory}, we compute the class-label ESD (\cref{def:esd}) using the training and validation labels and then select the $k$ eigenvectors with the highest ESD. The model itself is trained only on the training labels, and no test labels are used for selection, training or tuning. 
We found it helpful to smooth the ESD using a boxcar filter before performing the selection. The full algorithm is given in \cref{app:selection_alg}.
 

\textbf{Architecture Modifications:}
In \cref{sec:motivation} we see the importance of appropriate normalization of the position encodings. In addition, we find improved performance when preprocessing the node features and position encodings with two independent MLPs, followed by concatenation to form the transformer's input tokens:

\vspace{-2mm}
\begin{equation*}
\label{eq:gt*}
\begin{aligned}
\mZ_{\text{GT}\btsnosp}
&= \text{MLP}_{\text{n}}(\mX_{\text{node}}) \,\Vert\,
   \text{MLP}_{\text{p}}(\text{norm}(\mX_{\text{pos}})), \\
\mY_{\text{GT}\btsnosp}
&= \text{Transformer}(\mZ_{\text{GT}\btsnosp}) \mW_{\text{out}} .
\end{aligned}
\end{equation*}

Here, $\text{norm}(\cdot)$ denotes row-wise $\ell_2$ normalization. As we show in \cref{sec:ablations}, this simple modification significantly improves performance when we increase the number of selected eigenvectors.

\textbf{Complexity:}
BTS needs the Laplacian eigenvectors before it can rank them. For graphs with at most 8192 nodes, we compute the full eigendecomposition, which costs $\mathcal{O}(n^3)$ time and $\mathcal{O}(n^2)$ memory. For larger graphs, we compute only the 4096 lowest- and 4096 highest-frequency eigenvectors with a partial eigensolver. 
Since eigenvectors only have to be computed once, this cost is amortized over training and hyperparameter tuning.
In \cref{sec:bts_k}, we show that BTS keeps most of its performance gains even when it ranks only 512 eigenvectors.
Once the eigenvectors are available, the selection procedure is a single matrix product $\mV_\text{train}^\top\mY_\text{train}$, followed by smoothing and sorting the scores. It runs once per graph before training. 

\begin{table*}
\caption{\footnotesize 
\textbf{Node classification performance on heterophilic benchmarks. }
Baseline models for which results were reproduced by us are marked by $\dagger$.
Performance for other baselines is reported from existing literature, with ``-'' indicating the absence of a particular evaluation in existing literature. 
Results are reported as mean $\pm$ standard error of the mean (SEM) over 10 splits.
The \topone{top-1\textsuperscript{st}}, \toptwo{top-2\textsuperscript{nd}}, and \topthree{top-3\textsuperscript{rd}} results are highlighted. 
}
\label{tab:results_heterophilic}

\centering
\setlength{\tabcolsep}{3pt}
\setlength{\extrarowheight}{0.5mm}
\resizebox{\textwidth}{!}{
\begin{tabular}{lll >{}l>{}lll>{}R}
\toprule
\textbf{Model}
& \textbf{Chameleon}
& \textbf{Squirrel}
& \textbf{Chameleon (filt.)}
& \textbf{Squirrel (filt.)}
& \textbf{Tolokers}
& \textbf{Ratings}
\\

\specialrule{.8pt}{1pt}{1pt}

GCN
& 38.44\tpms{0.61} & 31.52\tpms{0.22} & \topthree{46.29\tpms{1.08}} & \topone{45.01\tpms{0.52}} & 83.64\tpms{0.21} & 48.70\tpms{0.20} 
\\

GraphSAGE
& 58.73\tpms{0.53} & 41.61\tpms{0.23} & 44.81\tpms{1.50} & 40.78\tpms{0.46} & 82.43\tpms{0.14} & \toptwo{53.63\tpms{0.12}} 
\\

GAT
& 48.36\tpms{0.50} & 36.77\tpms{0.53} & 44.13\tpms{1.32} & 41.73\tpms{0.65} & 83.73\tpms{0.14} & 52.70\tpms{0.20} 
\\

H\textsubscript{2}GCN
& 60.11\tpms{0.68} & 36.48\tpms{0.59} & 26.75\tpms{1.15} & 35.10\tpms{0.36} & 73.35\tpms{0.32} & 36.47\tpms{0.07} 
\\

\specialrule{.8pt}{1pt}{1pt}




NodeFormer
& 36.38\tpms{1.22} & 38.89\tpms{0.84} & 43.73\tpms{1.03} & 37.07\tpms{2.90} & 78.10\tpms{0.33} & 43.79\tpms{0.18} 
\\ 
SGFormer  
& 45.21\tpms{1.18} & 42.65\tpms{1.33} & 44.21\tpms{0.97} & 43.74\tpms{0.79} & - & \topone{54.14\tpms{0.20}} 
\\
Polyformer$^\dagger$
& {63.75\tpms{0.48}}
& {43.19\tpms{0.69}}
& {45.49\tpms{1.06}}
& {42.72\tpms{0.71}}
& {85.11\tpms{0.27}}
& {50.02\tpms{0.17}}
\\
Polynormer$^\dagger$
& {\topone{74.34\tpms{0.63}}}
& {\topone{66.91\tpms{0.73}}}
& {43.53\tpms{1.01}}
& {42.71\tpms{0.71}}
& {84.52\tpms{0.09}}
& {\topthree{52.72\tpms{0.17}}}
\\

CoBformer$^\dagger$
& {53.82\tpms{0.48}}
& {38.36\tpms{0.57}}
& {45.48\tpms{0.48}}
& {40.14\tpms{0.32}}
& {81.85\tpms{0.08}}
& {50.83\tpms{0.19}}
\\
\specialrule{.4pt}{1pt}{1pt}

Specformer$^\dagger$
& 73.49\tpms{0.59}
& {63.65\tpms{0.59}}
& {40.57\tpms{1.15}}
& {39.65\tpms{0.51}}
& {80.86\tpms{0.27}}
& {51.54}\tpms{0.09}
\\

\specialrule{.4pt}{1pt}{1pt}

GT$^\dagger$
& 50.48\tpms{0.66} 
& 34.70\tpms{0.56} 
& 38.07\tpms{1.02} 
& 39.86\tpms{0.62}
& 80.30\tpms{0.29} 
& 49.02\tpms{0.19} 
\\



\rowcolor{tablebg_bts}
\textbf{GT\textsubscript{BTS}}
& \topthree{73.51\tpms{0.35}} \textbf{\small +23.03}$\uparrow$
& \topthree{65.06\tpms{0.61}} \textbf{\small +30.36}$\uparrow$
& 45.92\tpms{0.79} \textbf{\small +7.85}$\uparrow$
& 40.46\tpms{0.71} \textbf{\small +0.60}$\uparrow$
& 84.45\tpms{0.21} \textbf{\small +4.15}$\uparrow$
& 50.37\tpms{0.15} \textbf{\small +1.35}$\uparrow$
\\

\specialrule{.4pt}{1pt}{1pt}
NAGphormer$^\dagger$
& 52.41\tpms{0.70} 
& 40.21\tpms{0.56} 
& 44.13\tpms{1.25}
& 41.82\tpms{0.54}
& 83.69\tpms{0.27} 
& 50.16\tpms{0.22} 
\\
\rowcolor{tablebg_bts}
\textbf{NAGphormer$_\text{BTS}$}
& \toptwo{73.90\tpms{0.53}} \textbf{\small +21.49}$\uparrow$
& 65.04\tpms{0.53} \textbf{\small +24.83}$\uparrow$
& \topone{49.85\tpms{1.19}} \textbf{\small +5.72}$\uparrow$
& \topthree{44.56\tpms{0.77}} \textbf{\small +2.74}$\uparrow$
& \topthree{85.47\tpms{0.23}} \textbf{\small +1.78}$\uparrow$
& 50.03\tpms{0.23} \textbf{\small -0.13}$\downarrow$
\\

\specialrule{.4pt}{1pt}{1pt}
GraphGPS$^\dagger$
& 60.92\tpms{0.80} 
& 43.43\tpms{0.46} 
& 44.86\tpms{1.18}
& 43.16\tpms{0.66}
& \toptwo{86.29\tpms{0.22}} 
& 50.19\tpms{0.16} 
\\

\rowcolor{tablebg_bts}
\textbf{GraphGPS\textsubscript{BTS}}
& 73.36\tpms{0.36} \textbf{\small +12.44}$\uparrow$
& \toptwo{66.36\tpms{0.49}} \textbf{\small +22.93}$\uparrow$
& \toptwo{48.27\tpms{0.91}} \textbf{\small +3.41}$\uparrow$
& \toptwo{44.74\tpms{0.66}} \textbf{\small +1.58}$\uparrow$
& \topone{86.31\tpms{0.20}} \textbf{\small +0.02}$\uparrow$
& 51.33\tpms{0.18} \textbf{\small +1.14}$\uparrow$
\\

\specialrule{.8pt}{1pt}{0pt}
\end{tabular}
}
\end{table*}

\section{Results}
\label{sec:results}

We evaluate BTS on three graph transformer backbones across a diverse set of node classification benchmarks. First, we compare each backbone with and without BTS, along with GNNs and recent graph transformers, on heterophilic (\cref{tab:results_heterophilic}), homophilic (\cref{tab:results_homophilic}) and long-range (\cref{tab:results_lrgb}) graphs. We then visualize the attention matrices of the trained models and examine whether they show the class-wise block structure predicted by our analysis (\cref{fig:attn_matrices}). Next, we conduct ablations to validate the spectral expansion and our encoder design (\cref{tab:abla_encoder}). We also evaluate the consistency of BTS across datasets by comparing it with fixed band-based heuristics (\cref{tab:abla_selection}). Finally, we evaluate BTS when only a small part of the spectrum is computed, using the 256 lowest- and 256 highest-frequency eigenvectors (\cref{sec:bts_k}).

\textbf{Experimental setup:} 
We evaluate BTS with three backbones: GT \citep{dwivedi2020generalization}, a vanilla transformer with attention between all nodes; GraphGPS \citep{rampavsek2022recipe}, which combines this attention with message passing; and NAGphormer \citep{chen2023nagphormer}, which applies attention over the $K$-hop features of each node.
For each backbone, the base model truncates the spectrum to the $k \leq 16$ lowest-frequency eigenvectors, as in prior work (\cref{tab:k_in_lit}).
Models with the subscript BTS use our eigenvector selection, with $k \leq 8192$, and our modified input encoder (\cref{sec:methods}).
We report AU-ROC on Tolokers and accuracy on all other datasets.
Details about the datasets and hyperparameters are in \cref{app:baseline_sources,app:hp_spaces}.


\subsection{Main Results}

\textbf{Heterophilic benchmarks:} BTS improves all three backbones on nearly every heterophilic graph (\cref{tab:results_heterophilic}).
On \textit{Chameleon} and \textit{Squirrel}, GT improves by 23.0\% and 30.4\% and becomes competitive with the strongest baselines, Polynormer \citep{deng2024polynormer} and Specformer \citep{bospecformer}.
However, these two graphs contain duplicate nodes shared between the training and test sets \citep{platonov2023critical}, so we also evaluate on their filtered versions.
There, BTS improves the backbones by up to 7.9\% on \textit{Chameleon} and 2.7\% on \textit{Squirrel}, and NAGphormer\bts achieves the best result on \textit{Chameleon}.
GT also improves by 4.2\% on \textit{Tolokers}.
These improvements can be explained by the class-label ESD (\cref{fig:sed,fig:esd_all_datasets}), where the 16 lowest-frequency eigenvectors contain less than half of the energy on all six graphs.
This highlights that the reliance on low-frequency truncation has been a critical bottleneck for graph transformers.

\begin{table*}[t]
\caption{\footnotesize 
\textbf{Node classification accuracy (\%) on homophilic benchmarks. }
Baseline models for which results were reproduced by us are marked by $\dagger$.
Performance for other baselines is reported from existing literature, with ``-'' indicating the absence of a particular evaluation in existing literature. 
Results are reported as mean $\pm$ standard error of the mean (SEM) over 10 splits, except for WikiCS, which has 20 splits.
The \topone{top-1\textsuperscript{st}}, \toptwo{top-2\textsuperscript{nd}}, and \topthree{top-3\textsuperscript{rd}} results are highlighted.
}
\label{tab:results_homophilic}
\centering
\setlength{\tabcolsep}{3pt}
\setlength{\extrarowheight}{0.5mm}
\resizebox{\textwidth}{!}{

\begin{tabular}{lllllll>{}R}
\toprule
\textbf{Model} & \textbf{Physics} & \textbf{CS} & \textbf{Photo} & \textbf{Computers} & \textbf{WikiCS} & \textbf{ogbn-arXiv} 
\\
\specialrule{.4pt}{2pt}{0pt}
\specialrule{.4pt}{0pt}{2pt}
GCN$^\dagger$
& \toptwo{97.16\tpms{0.06}}
& 95.49\tpms{0.09}
& 95.56\tpms{0.17}
& \toptwo{92.25\tpms{0.15}}
& 79.50\tpms{0.15}
& \topone{73.53\tpms{0.04}}
\\
GraphSAGE$^\dagger$
& 96.76\tpms{0.06}
& 95.55\tpms{0.14}
& 95.74\tpms{0.17}
& 92.05\tpms{0.17}
& 80.17\tpms{0.09}
& \topthree{73.00\tpms{0.09}}
\\
GAT$^\dagger$
& 96.99\tpms{0.03}
& 95.34\tpms{0.19}
& \topthree{95.90\tpms{0.13}}
& 91.85\tpms{0.19}
& \topone{80.37\tpms{0.13}}
& \toptwo{73.30\tpms{0.06}}
\\
H\textsubscript{2}GCN
& 96.28\tpms{0.04}
& 94.02\tpms{0.10}
& 91.56\tpms{0.25}
& 89.33\tpms{0.09}
& -
& 68.29\tpms{0.21}
\\
\specialrule{.4pt}{0pt}{2pt}
NodeFormer 
& 96.45\tpms{0.09} 
& 95.64\tpms{0.07} 
& 93.46\tpms{0.11} 
& 86.98\tpms{0.20} 
& 74.73\tpms{0.21}
& 59.90\tpms{0.13}
\\
SGFormer   
& 96.60\tpms{0.06} 
& 94.78\tpms{0.11} 
& 95.10\tpms{0.15} 
& 91.99\tpms{0.22}
& 73.46\tpms{0.13}
& 72.63\tpms{0.04}
\\
Exphormer  
& 96.89\tpms{0.03} 
& 94.93\tpms{0.00} 
& 95.35\tpms{0.07} 
& 91.47\tpms{0.05} 
& 78.19\tpms{0.06}
& 71.27\tpms{0.09}
\\
SpExphormer 
& 96.70\tpms{0.02} 
& 95.00\tpms{0.05} 
& 95.33\tpms{0.15} 
& 91.09\tpms{0.03} 
& 78.20\tpms{0.03}
& 70.82\tpms{0.08}
\\
Polyformer$^\dagger$
& {97.06\tpms{0.08}}
& {95.57\tpms{0.10}}
& {\topone{95.98\tpms{0.16}}}
& {\topthree{92.22\tpms{0.14}}}
& 79.69\tpms{0.10}
& 71.73\tpms{0.09}
\\
Polynormer$^\dagger$
& {96.62\tpms{0.07}}
& {95.28\tpms{0.12}}
& {95.58\tpms{0.19}}
& {91.74\tpms{0.20}}
& {79.16\tpms{0.15}}
& {71.23\tpms{0.09}}
\\
CoBformer$^\dagger$
& {96.49\tpms{0.03}}
& {94.99\tpms{0.04}}
& {94.12\tpms{0.10}}
& {90.87\tpms{0.09}}
& {\toptwo{80.26\tpms{0.05}}}
& 72.69\tpms{0.04}
\\
\specialrule{.4pt}{1pt}{1pt}

Specformer$^\dagger$
& {97.04\tpms{0.06}}
& {\toptwo{95.84\tpms{0.13}}}
& {92.18\tpms{0.20}}
& {\topone{92.87\tpms{0.09}}}
& {\topthree{80.23\tpms{0.14}}}
& {70.20\tpms{0.05}}
\\
\specialrule{.4pt}{1pt}{1pt}
GT$^\dagger$
& 96.02\tpms{0.06} 
& 94.66\tpms{0.14} 
& 91.59\tpms{0.22} 
& 85.65\tpms{0.19} 
& 72.91\tpms{0.13}
& 55.68\tpms{0.12}
\\



\rowcolor{tablebg_bts}
\textbf{GT\textsubscript{BTS}}
& 96.92\tpms{0.05} \textbf{\small +0.90}$\uparrow$
& 95.55\tpms{0.13} \textbf{\small +0.89}$\uparrow$
& \toptwo{95.95\tpms{0.15}} \textbf{\small +4.36}$\uparrow$
& 91.52\tpms{0.17} \textbf{\small +5.87}$\uparrow$
& 78.94\tpms{0.06} \textbf{\small +6.03}$\uparrow$
& 70.30\tpms{0.04} \textbf{\small +14.62}$\uparrow$
\\

\specialrule{.4pt}{1pt}{1pt}
NAGphormer$^\dagger$
& 96.98\tpms{0.04} 
& \topthree{95.71\tpms{0.08}} 
& 95.51\tpms{0.13} 
& 91.39\tpms{0.13} 
& 78.73\tpms{0.15}
& 69.43\tpms{0.10} 
\\

\rowcolor{tablebg_bts}
\textbf{NAGphormer\textsubscript{BTS}} 
& 97.10\tpms{0.06} \textbf{\small +0.12}$\uparrow$
& 95.60\tpms{0.11} \textbf{\small -0.11}$\downarrow$
& \topthree{95.90\tpms{0.12}} \textbf{\small +0.39}$\uparrow$
& 92.15\tpms{0.11} \textbf{\small +0.76}$\uparrow$
& 79.42\tpms{0.12} \textbf{\small +0.69}$\uparrow$
& 71.29\tpms{0.04} \textbf{\small +1.86}$\uparrow$
\\

\specialrule{.4pt}{1pt}{1pt}
GraphGPS$^\dagger$
& \topthree{97.13\tpms{0.05}} 
& 95.70\tpms{0.12}
& 95.35\tpms{0.14} 
& 91.64\tpms{0.15} 
& 77.67\tpms{0.16}
& 65.16\tpms{0.46} 
\\

\rowcolor{tablebg_bts}
\textbf{GraphGPS\textsubscript{BTS}}
& \topone{97.29\tpms{0.07}} \textbf{\small +0.16}$\uparrow$
& \topone{95.96\tpms{0.09}} \textbf{\small +0.26}$\uparrow$
& 95.87\tpms{0.14} \textbf{\small +0.52}$\uparrow$
& 92.13\tpms{0.15} \textbf{\small +0.49}$\uparrow$
& 79.47\tpms{0.11} \textbf{\small +1.80}$\uparrow$
& 70.92\tpms{0.10} \textbf{\small +5.76}$\uparrow$
\\

\specialrule{.8pt}{1pt}{1pt}
\end{tabular}

}
\vspace{-6mm}
\end{table*}

\begin{wrapfigure}[11]{r}{0.42\textwidth}
    \vspace{-5mm}
    \centering
    \includegraphics[width=0.42\textwidth]{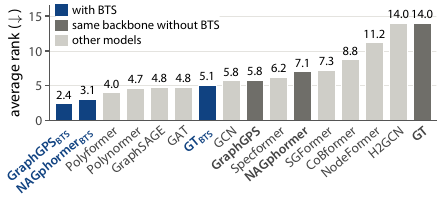}
    \vspace{-7mm}
    \caption{
        \footnotesize
        \textbf{Average rank across hetero- and homophilic datasets:}
        Simple architectures become competitive with recent models by incorporating BTS.
    }
    \label{fig:avgrank}
    \vspace{-2mm}
\end{wrapfigure}
\textbf{Homophilic benchmarks:} BTS also improves the backbones on homophilic graphs (\cref{tab:results_homophilic}).
GT improves by 5.9\% on \textit{Computers}, 6.0\% on \textit{WikiCS} and 14.6\% on \textit{ogbn-arXiv}.
These gains are on graphs where low-frequency truncation is a natural fit, since neighboring nodes tend to share labels.
While most of the class-label energy is in the low frequencies (\cref{fig:esd_all_datasets}), 16 eigenvectors are not enough to capture it.
Moreover, some graphs, such as \textit{Computers} and \textit{WikiCS}, also have energy in the middle and at the high end of the spectrum.
NAGphormer and GraphGPS already aggregate information from local neighborhoods, so their gains are smaller but consistent across nearly all datasets.

\begin{wraptable}[12]{r}{0.42\textwidth}
\vspace{-7mm}
\caption{
\footnotesize
\textbf{Accuracy (\%) on the long-range City-Networks benchmark~\citep{liang2025towards}:}
Results are reported as mean $\pm$ standard error of the mean (SEM) over 10 seeds. The \topone{top-1\textsuperscript{st}}, \toptwo{top-2\textsuperscript{nd}}, and
\topthree{top-3\textsuperscript{rd}} results are highlighted.
}
\label{tab:results_lrgb}
\vspace{-3mm}
\centering
\setlength{\tabcolsep}{10pt}
\setlength{\extrarowheight}{0.5mm}
\footnotesize
\renewcommand{\arraystretch}{0.95}

\resizebox{0.40\textwidth}{!}{%
\begin{tabular}{lll}
\toprule
\hspace{-6pt}\textbf{Model} & \textbf{Paris} & \textbf{Shanghai} \\
\midrule
\hspace{-6pt}GCN & 47.30\tpms{0.06} & 52.40\tpms{0.09} \\
\hspace{-6pt}GraphSAGE & 49.10\tpms{0.19} & \topone{60.40\tpms{0.09}} \\
\hspace{-6pt}SGFormer & 45.00\tpms{0.06} & 53.50\tpms{0.09} \\
\specialrule{.4pt}{0pt}{2pt}
\hspace{-6pt}GT & 15.46\tpms{1.24} & 21.05\tpms{0.16} \\
\rowcolor{tablebg_bts}
\hspace{-6pt}\textbf{GT$_\text{BTS}$} & \toptwo{53.79\tpms{0.05}} \textbf{+38.33}$\uparrow$ & 52.66\tpms{0.26} \textbf{+31.61}$\uparrow$ \\
\specialrule{.4pt}{0pt}{2pt}
\hspace{-6pt}NAGphormer & 25.26\tpms{0.11} & 24.94\tpms{0.09} \\
\rowcolor{tablebg_bts}
\hspace{-6pt}\textbf{NAGphormer$_\text{BTS}$} & \topthree{53.68\tpms{0.07}} \textbf{+28.42}$\uparrow$ & \toptwo{57.26\tpms{0.11}} \textbf{+32.32}$\uparrow$ \\
\specialrule{.4pt}{0pt}{2pt}
\hspace{-6pt}GraphGPS & 28.99\tpms{0.10} & 28.46\tpms{0.10} \\
\rowcolor{tablebg_bts}
\hspace{-6pt}\textbf{GraphGPS$_\text{BTS}$} & \topone{54.12\tpms{0.07}} \textbf{+25.13}$\uparrow$ & \topthree{55.31\tpms{0.10}} \textbf{+26.85}$\uparrow$ \\
\bottomrule
\end{tabular}
}
\vspace{-4mm}
\end{wraptable}
\textbf{Average rank:} Since no single model is the best on every dataset, we compare the average rank of all models across both heterophilic and homophilic datasets (\cref{fig:avgrank}).
BTS substantially improves the rank of all three backbones, with GraphGPS moving from 9th to 1st place, NAGphormer from 11th to 2nd, and GT from last to 7th.
As a result, the top two models are older backbones with BTS, ahead of more recent graph transformers such as Polynormer and Polyformer \citep{ma2024polyformer}.
Even GT, the oldest and simplest of the three, ranks above more complex models such as Specformer \citep{bospecformer} and CoBformer \citep{xingless}.
This suggests that these backbones were mainly limited by how they used the graph spectrum, and not by their attention mechanism.

\textbf{Long-range benchmarks:} Despite having global attention, graph transformers often suffer from overglobalization \citep{xingless} and perform poorly on long-range tasks. As shown in \cref{tab:results_lrgb}, BTS achieves substantial improvements over baseline architectures on the City-Networks benchmark \citep{liang2025towards}. Notably, GT performance increases by over 38\% on \textit{Paris} and 31\% on \textit{Shanghai}, and with BTS, all three backbones outperform all baselines on \textit{Paris}. On these graphs, the 16 lowest-frequency eigenvectors contain only around 15\% of the class-label energy, so the base models miss most of the class information.

\begin{figure*}[b]
\centering
\includegraphics[width=\textwidth]{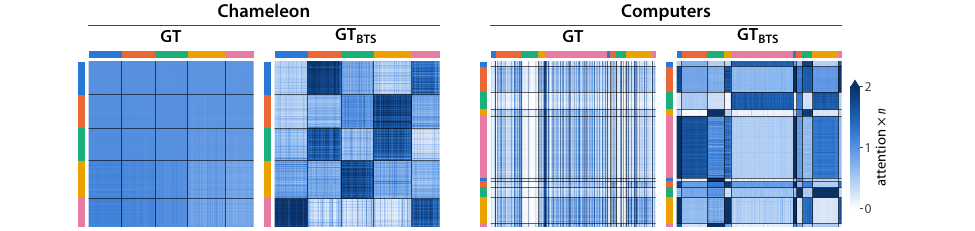}
\caption{\footnotesize {\bf Attention matrices: vanilla GT vs.\ GT\textsubscript{BTS} on Chameleon (left) and Computers (right).} BTS leads to a clearer class-wise block structure, consistent with our prediction that such attention patterns are optimal for node classification (\cref{sec:optimal_attn}).
These attention matrices correspond to the first head in the last layer after softmax, with nodes sorted by class (refer to Appendix~\ref{app:full_attn_matrices} for all layers and heads).
}
\label{fig:attn_matrices}
\vspace{-1em}
\end{figure*}

\textbf{Attention Matrices:}
Our analysis (\cref{sec:theory}) shows that the optimal attention matrix for node classification has a class-wise block structure.
The eigenvectors selected by BTS allow the model to approximate this structure.
The blocks in \cref{fig:attn_matrices} are much clearer in GT\bts than in GT.
We see the same trend on most of the 11 datasets in \cref{app:esd_attention}, even when we consider only attention between test nodes.
Furthermore, the superior performance of BTS models suggests these patterns are desirable for node classification.
We show all layers and heads for \textit{Chameleon} and \textit{Computers} in \cref{app:full_attn_matrices}.


\subsection{Ablations}
\label{sec:ablations}

We conduct ablation studies to isolate the contributions of two key factors: (i) the position encoding (PE) encoder design, and (ii) the eigenvector selection strategy. Our results show that architectural support is necessary to benefit from larger $k$, while principled selection is essential for consistent gains across datasets.

\textbf{Spectral expansion and encoder design:}
The results in Table~\ref{tab:abla_encoder} show that expanding $k$ (the number of eigenvectors) yields marginal gains without our encoder modifications. 
For example, GT on Chameleon improves by only 1.8\% (50.48\% to 52.28\%). This may explain why prior work often restricted $k$ to a small low-frequency set.
However, with the larger $k$, row-normalizing the position encodings provides a substantial improvement of 12.79\%, while with $k \leq 16$ it provides only 2.0\%. Furthermore, replacing the linear layer with an MLP provides an additional improvement of 2.76\%. We see the same trend on WikiCS, where the larger $k$ alone gives 0.84\% and our encoder modifications add another 4.71\%. This indicates that, while a broader spectrum of eigenvectors provides useful signal, careful design of the encoder is needed to fully utilize it.

\begin{table}
\caption{
\textbf{Ablation of our encoder modifications.}
Increasing the number of eigenvectors ($k$) alone offers only marginal gains without architectural modifications. The last row includes row-wise normalization of the eigenvectors with a Linear encoder, but keeps $k \leq 16$.
Results are reported as mean $\pm$ SEM over 10 splits (20 for WikiCS).
}
\label{tab:abla_encoder}
\centering
\setlength{\tabcolsep}{4pt}
\footnotesize
\begin{tabular}{lll >{}l>{}lll>{}R}
\toprule
\textbf{Ablation}
& \textbf{Chameleon}
& \textbf{Squirrel}
& \textbf{Tolokers}
& \textbf{Photo}
& \textbf{WikiCS}
& \textbf{Computers}
\\
\specialrule{.8pt}{1pt}{1pt}
Linear, $k\leq 16$
& 50.48\tpms{0.66} & 34.70\tpms{0.56} & 80.30\tpms{0.29} & 91.59\tpms{0.22} & 72.91\tpms{0.13} & 85.65\tpms{0.19}
\\ 
+ no bound on $k$ &
52.28\tpms{0.91} & 37.71\tpms{0.57} & 82.78\tpms{0.31} & 91.54\tpms{0.11} & 73.75\tpms{0.14} & 87.21\tpms{0.17}
\\ 
+ norm &
65.07\tpms{0.34} & 56.96\tpms{0.39} & \textbf{84.05\tpms{0.20}} & 91.66\tpms{0.18} & 77.67\tpms{0.11} & \textbf{91.39\tpms{0.13}}
\\
+ MLP &
\textbf{67.83\tpms{0.58}} & \textbf{62.91\tpms{0.33}} & 83.91\tpms{0.17} & \textbf{94.46\tpms{0.15}} & \textbf{78.46\tpms{0.13}} & 91.26\tpms{0.13}
\\
\specialrule{.4pt}{1pt}{1pt}
Linear, $k\leq 16$ + norm &
52.48\tpms{0.75} & 37.50\tpms{0.53} & 82.85\tpms{0.21} & 91.52\tpms{0.20} & 73.36\tpms{0.13} & 85.56\tpms{0.10}
\\
\specialrule{.4pt}{1pt}{1pt}
\end{tabular}
\end{table}

\textbf{Eigenvector selection strategies:}
In Table~\ref{tab:abla_selection}, we compare BTS with using the full spectrum and with four selection heuristics that we introduce for this ablation: low-only, high-only, low+high, and low+med+high. Each heuristic retains specific spectral bands, and all of them use our encoder and a tuned $k$.
Using the full spectrum is no better than the baseline with $k \leq 16$, likely due to overfitting.
All four heuristics outperform the baseline, but their effectiveness is inconsistent: high-only is best on the heterophilic Chameleon and Squirrel, whereas low-only is best on the homophilic WikiCS and Computers. In contrast, BTS consistently achieves the best results without having to choose a spectral band for each dataset. Across the eight datasets in \cref{app:heuristics_welch}, BTS always ranks first (alone or tied) in pairwise significance tests, with an average rank of 1.00 compared to 2.12 for the best heuristic.

\textbf{Limited training labels:}
We also compare GT and GT\bts when fewer training labels are available. GT\bts outperforms GT on Chameleon, Squirrel, WikiCS and Computers, even with only 25\% of the training labels (\cref{app:few_shot}).


\begin{table}[t]
\caption{
\footnotesize
Impact of eigenvector selection strategies on the performance of GT$^*$. The baseline is GT with low-frequency truncation ($k \leq 16$).
Results are reported as mean $\pm$ SEM over 10 splits (20 for WikiCS).
The \topone{top-1\textsuperscript{st}}, \toptwo{top-2\textsuperscript{nd}}, and \topthree{top-3\textsuperscript{rd}} results are highlighted.
}
\label{tab:abla_selection}
\centering
\footnotesize
\begin{tabular*}{0.7\linewidth}{@{\extracolsep{\fill}}lcccc}
\toprule
\textbf{Eigenvector Selection}
& \textbf{Chameleon}
& \textbf{Squirrel}
& \textbf{WikiCS}
& \textbf{Computers} \\
\midrule
Baseline
& 50.48\tpms{0.66}
& 34.70\tpms{0.56}
& 72.91\tpms{0.13}
& 85.65\tpms{0.19} \\
Full spectrum
& 48.14\tpms{0.96}
& 35.30\tpms{0.51}
& 72.35\tpms{0.16}
& 85.20\tpms{0.09} \\
Low-only
& 67.83\tpms{0.58}
& 62.91\tpms{0.33}
& \toptwo{78.46\tpms{0.13}}
& \toptwo{91.26\tpms{0.13}} \\
High-only
& \toptwo{72.79\tpms{0.43}}
& \toptwo{63.22\tpms{0.55}}
& 73.45\tpms{0.09}
& 89.80\tpms{0.17} \\
Low + High
& \topthree{72.50\tpms{0.29}}
& \topthree{63.19\tpms{0.47}}
& \topthree{78.37\tpms{0.12}}
& \topthree{90.99\tpms{0.16}} \\
Low + Med. + High
& 66.51\tpms{0.59}
& 44.66\tpms{0.50}
& 75.38\tpms{0.13}
& 89.79\tpms{0.10} \\
\textbf{BTS}
& \topone{\textbf{73.51\tpms{0.35}}}
& \topone{\textbf{65.06\tpms{0.61}}}
& \topone{\textbf{78.94\tpms{0.06}}}
& \topone{\textbf{91.52\tpms{0.17}}} \\
\bottomrule
\end{tabular*}
\end{table}

\subsection{Applying BTS on smaller Eigenvector sets}
\label{sec:bts_k}

\begin{figure}[t]
    \centering
    \includegraphics[width=\textwidth]{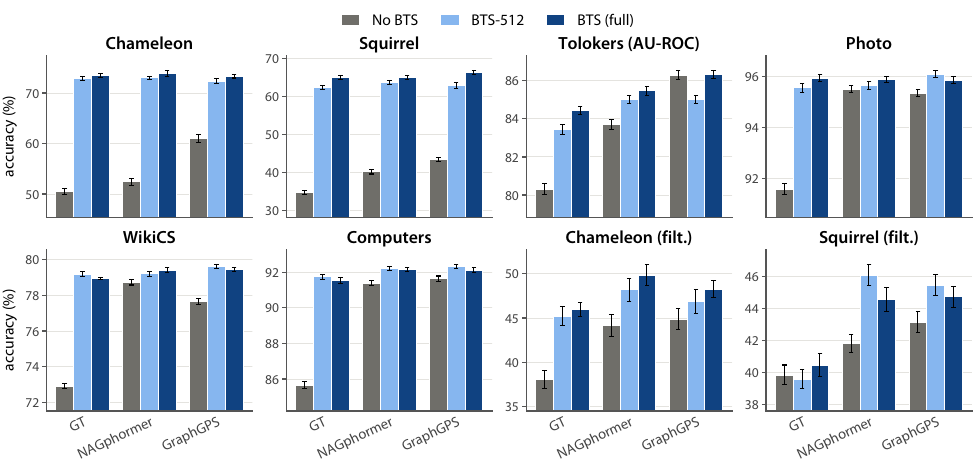}
    \vspace{-5mm}
    \caption{
        \footnotesize
        \textbf{BTS with a restricted candidate pool.}
        Accuracy of GT, NAGphormer and GraphGPS without BTS, with BTS-512, and with full BTS. BTS-512 selects only from the 256 lowest- and 256 highest-frequency eigenvectors. Tolokers reports AU-ROC. Bars show mean $\pm$ SEM over splits, and y-axes do not start at zero.
    }
    \label{fig:bts_k_bars}
\end{figure}

BTS selects the best eigenvectors from however many are computed: it ranks whichever eigenvectors are available by their class-aligned energy and keeps the top ones.
For ogbn-arXiv, our main results already use only a small part of the spectrum.
Here, we go further with \textbf{BTS-512}, which selects from only the 256 lowest- and 256 highest-frequency eigenvectors.
As shown in \cref{fig:bts_k_bars}, BTS still helps with this small set: BTS-512 improves the backbone in 22 of the 24 cases (3 backbones on 8 datasets) and usually recovers most of the gain of full BTS.
On filtered Chameleon, for example, it improves GT from 38.07\% to 45.22\%, close to the 45.92\% of full BTS.
See \cref{app:bts_k_all} for additional datasets.
In practice, we recommend computing as many eigenvectors as the compute budget allows and letting BTS select from them.

\section{Related Work}
\label{sec:related_work}

\textbf{Graph Transformers:}  
Graph transformers allow graph nodes to interact globally via self-attention \cite{dwivedi2020generalization}.
Since self-attention is permutation-equivariant, graph transformers inject structural information using position encodings (PEs) or structural attention biases.
PEs augment node-level tokens with a \textit{position vector} (or encoding) before processing \cite{dwivedi2020generalization, dwivedi2022graph, kreuzer2021rethinking, chen2023nagphormer}.
In contrast, structural attention biases directly manipulate attention matrices to guide node interactions \cite{ying2021transformers, airale2025simple, dam-gt, grpe, luo2024enhancing, rampavsek2022recipe, stoll2025generalizable, goat, Zhao2021GophormerET}.
Laplacian position encodings (LPEs) \cite{dwivedi2020generalization} were among the earliest approaches for graph transformers, and later structural attention biases became more prominent.


\textbf{Graph Transformers and Position Encodings:}  
Laplacian eigenvectors are a common choice for position encoding \cite{hoang2024survey}. However, nearly all graph transformers adopt a biased heuristic: truncating the spectrum to the first $k$ low-frequency eigenvectors. Examples include GT \cite{dwivedi2020generalization}, NAGphormer \cite{chen2023nagphormer}, GraphTrans \cite{wu2021representing}, GraphGPS \cite{rampavsek2022recipe}, UGT \cite{lee2024transitivity}, SAN \cite{kreuzer2021rethinking}, and SAT \cite{chen2022structure}. Scalability-oriented variants such as ANS-GT~\cite{zhang2022hierarchical}, Gapformer~\cite{liu2023gapformer}, and Exphormer~\cite{shirzad2023exphormer}, which focus on efficient attention, also retain the same position encoding heuristic. 
TokenGT~\cite{kim2022pure} incorporates both low- and high-frequency eigenvectors, but relies on fixed splits rather than task-driven selection.
Closest to our work, LLPE~\cite{ito2025learning} learns to weight the eigenvectors as a function of their eigenvalues while training the model. In contrast, BTS uses the class labels to rank the eigenvectors before training, and only the selected eigenvectors are given to the model.


\textbf{The Role of High-Frequency Signals in Node Classification:}  
In contrast, the MPNN literature increasingly emphasizes the importance of high-frequency information, particularly for heterophilic graphs.  
 Spectral methods explicitly operate in the frequency domain and modulate both low- and high-frequency signals \cite{wu2019simplifying, dong2020graph}.
Early models such as Spectral CNN \cite{bruna2013spectral} and ChebNet \cite{defferrard2016convolutional} introduced learnable filters over eigenvalues, and subsequent works, such as adaptive propagation \cite{chien2020adaptive}, complete spectral filtering \cite{luan2020complete}, and frequency-based feature selection \cite{bo2021beyond}, demonstrated that high-frequency information is critical for node-level expressiveness. These techniques explicitly exploit high-frequency modes, while adaptive approaches such as AdaGNN \cite{dong2021adagnn} and spectral attention \cite{chang2021spectral} dynamically balance contributions from different parts of the spectrum.  

\section{Conclusion}
\label{sec:conclusion}

In this work, we revisit the use of Laplacian position encodings in graph transformers, where low-frequency truncation is the common default and the choice of eigenvectors has received little attention. We first show that expanding to a broader spectrum yields significant performance gains when eigenvectors are properly normalized.
Next, we present a principled framework for improving position encodings by selecting Laplacian eigenvectors that align with task-relevant structure. We show that optimal attention matrices for node classification exhibit a class-wise block structure and that the eigenvectors most correlated with the labels are best suited to approximate them. These insights lead to \emph{Broaden the Spectrum} (BTS), a simple, architecture-agnostic method for selecting and utilizing Laplacian eigenvectors as position encodings.

Empirically, we find that class-discriminative signal is rarely confined to just the lowest frequencies, and that fixed band-based heuristics (low-only, high-only, low+high, low+med+high) have highly inconsistent performance across datasets. No single heuristic achieves the best results on a diverse set of graphs. In contrast, BTS adapts to each dataset by selecting the frequencies that carry class signal, consistently matching or outperforming data-agnostic strategies.

Overall, our work highlights that a primary bottleneck of LPE-based graph transformers on node classification is the under-utilization of the graph spectrum. By broadening the spectrum with data-driven selection and a modified input encoder, we enable even simple graph transformers to reach performance comparable to recent models across a wide range of benchmarks. As BTS and our analysis are tailored to the supervised node classification setting, extending these principles to tasks such as graph classification and self-supervised pretraining remains a promising direction for future work.

\section*{Acknowledgments and Disclosure of Funding}
We thank Sergey Shuvaev, Javier Porras-Valenzuela and Keertika Saroj for insightful discussions and feedback on this manuscript. This work is supported by NSF awards IIS-2212182 and IIS-2146072, as well as generous gifts from the Sloan Foundation, the McKnight Foundation, and the CIFAR Learning in Machines and Brains Program. This work would not have been possible without the computing resources provided by the Penn Advanced Research Computing Center (PARCC) at the University of Pennsylvania. 
This work also used resources available through the National Research Platform (NRP) \cite{10.1145/3708035.3736060} at the University of California, San Diego. NRP has been developed, and is supported in part, by funding from National Science Foundation, from awards 1730158, 1540112, 1541349, 1826967, 2112167, 2100237, and 2120019, as well as additional funding from community partners.

\bibliography{graphbib}
\bibliographystyle{tmlr}

\appendix
\section*{Appendix}

\section{Background}
\label{sec:background}

\subsection{Transformers}
\label{sec:transformers}

Transformers, introduced by \citet{vaswani2017}, are the foundation of many modern deep learning architectures. Each layer of a transformer consists of a Multi-Head Self-Attention (MHSA) mechanism followed by a Feedforward Network (FFN). Given a sequence of tokens $\mX \in \mathbb{R}^{N \times D}$, where $N$ is the sequence length and $D$ is the token dimension, the attention layer computes:
\begin{equation}
\label{eq:mhsa}
\text{MHSA}(\mX) = \sum_{h=1}^H \text{softmax}\left(\frac{(\mX \mW^h_Q) (\mX \mW^h_K)^T }{\sqrt{d}}\right) (\mX \mW^h_V) \mW^h_O
\end{equation}

The FFN applies a non-linear transformation
$\text{FFN}(\mX) = \sigma(\mX \mW_1) \mW_2$,
where $\sigma$ is an activation function such as ReLU.
Each transformer block combines MHSA and FFN with residual connections:
\begin{align}
\tilde{\mX} &= \mX + \text{MHSA}(\mX), \quad \mY = \tilde{\mX} + \text{FFN}(\tilde{\mX})
\end{align}

Stacking such blocks enables the model to capture complex dependencies across the input sequence.

\subsection{Graph transformers}
\label{sec:gt}

In simple graph transformers \cite{dwivedi2020generalization,ying2021transformers}, each node in the graph is represented by a token. Unlike Message Passing Neural Networks (MPNNs), which restrict pairwise interactions in each layer to a node’s immediate neighbors, transformers inherently lack such biases and model all node-to-node interactions by design. 
Connectivity information about the graph is typically incorporated in one of two ways: either through position encodings, with the input to the transformer being a combination of the feature vector of each node and its position encoding \cite{dwivedi2020generalization, rampavsek2022recipe}, or by adding structural bias directly into the attention matrix \cite{wu2022nodeformer,shirzad2023exphormer}. In this work, we focus on the former approach.

\section{BTS Eigenvector Selection Algorithm}
\label{app:selection_alg}
\cref{alg:selection} shows how BTS selects the eigenvectors (\cref{sec:methods}).

\renewcommand{\algorithmiccomment}[1]{\hfill \textcolor{gray}{$\triangleright$ #1}}

\begin{algorithm}[h]
   \caption{\footnotesize BTS eigenvector selection}
   \label{alg:selection}
   \vspace{-0.8em}
   \begin{list}{}{%
       \leftmargin=1.1em\itemindent=-1.1em\itemsep=0pt\parsep=0pt
   }
   \item \textbf{Input:} Laplacian eigenvectors $\mV \in \mathbb{R}^{n \times n}$,
   \item \hspace{\widthof{Input: }} Training and validation node indices $\mathcal{I}_\text{train}$,
   \item \hspace{\widthof{Input: }} Training and validation labels $\mY_{\text{train}} \in \{0,1\}^{n_{\text{train}} \times c}$,
   \item \hspace{\widthof{Input: }} Number of eigenvectors $k$, smoothing window $w$
   \item \textbf{Output:} Indices $\mathcal{I}_k$ of selected eigenvectors
   \end{list}
   \vspace{-0.8em}
   
   \begin{algorithmic}[1]
      \STATE $\mV_{\text{train}} \gets \mV[\mathcal{I}_\text{train}]$ \COMMENT{Restrict to training and validation nodes}
      \STATE $\tilde{\mY}_{\text{train}} \gets \mV_{\text{train}}^\top \mY_{\text{train}}$ \COMMENT{Graph Fourier transform}
      \FOR{$i=1$ {\bfseries to} $n$}
         \STATE $E_i \gets \|\tilde{\mY}_{\text{train}, i}\|_2^2$ \COMMENT{Compute energy spectrum}
      \ENDFOR
      \STATE $\text{ESD} \gets E / \sum_{i=1}^n E_i$ \COMMENT{Normalize energy}
      \STATE $\overline{\text{ESD}} \gets \text{BoxcarSmooth}(\text{ESD}, w)$
      \STATE {\bfseries return} $\text{TopK}(\overline{\text{ESD}}, k)$ \COMMENT{Return top-$k$ ESD indices}
   \end{algorithmic}
\end{algorithm}










\section{Ablations for all architectures}
\label{app:ablaions}
We conducted an ablation study in Section~\ref{sec:ablations} to evaluate the impact of higher-order spectral components, encoder design, and label-aware selection on GT. Here, we extend this analysis to all baseline transformer architectures. As shown in \autoref{tab:app_overfitting_exp}, the same trends hold across models, showing that access to more eigenvectors and a better encoder design can improve performance.

\begin{table}[h]
\caption{
\textbf{Ablation of the encoder modifications and eigenvector selection for all three backbones}, using the same variants as \cref{tab:abla_encoder} and \cref{tab:abla_selection}.
Results are reported as mean $\pm$ SEM over 10 splits (20 for WikiCS).
}
\label{tab:app_overfitting_exp}
\vspace{1mm}
\centering
\resizebox{0.7\textwidth}{!}{
\setlength{\tabcolsep}{3pt}
\setlength{\extrarowheight}{4pt}
\begin{tabular}{ll|l|l|l|l}
\toprule
& & \multicolumn{2}{c|}{\textbf{Heterophilic}} & \multicolumn{2}{c}{\textbf{Homophilic}} \\
\cmidrule{3-4}
\cmidrule{5-6}
\textbf{Model} 
& \textbf{Ablation}
& \multicolumn{1}{l}{\textbf{Chameleon}} 
& \multicolumn{1}{l|}{\textbf{Squirrel}} 
& \multicolumn{1}{l}{\textbf{WikiCS}} 
& \multicolumn{1}{l}{\textbf{Computers}} 
\\

\midrule
GT
& Linear, $k\leq 16$
& \better{50.48\tpms{0.66}} 
& \better{34.70\tpms{0.56}}
& \better{72.91\tpms{0.13}} 
& \better{85.65\tpms{0.19}} 
\\
& + no bound on $k$
& \better{52.28\tpms{0.91}} 
& \better{37.71\tpms{0.57}}
& \better{73.75\tpms{0.14}} 
& \better{87.21\tpms{0.17}} 
\\
& + norm
& \better{65.07\tpms{0.34}} 
& \better{56.96\tpms{0.39}}
& \better{77.67\tpms{0.11}} 
& \better{91.39\tpms{0.13}} 
\\
& + MLP
& \better{67.83\tpms{0.58}} 
& \better{62.91\tpms{0.33}}
& \better{78.46\tpms{0.13}} 
& \better{91.26\tpms{0.13}} 
\\
& Full spectrum
& \better{48.14\tpms{0.96}}   
& \better{35.30\tpms{0.51}} 
& \better{72.35\tpms{0.16}} 
& \better{85.20\tpms{0.09}}  
\\
\rowcolor{tablebg_bts}
& BTS
& \better{73.51\tpms{0.35}} 
& \better{65.06\tpms{0.61}}
& \better{78.94\tpms{0.06}} 
& \better{91.52\tpms{0.17}} 
\\
\noalign{\vskip-\aboverulesep}
\midrule
NAGphormer
& Linear, $k\leq 16$
& 52.41\tpms{0.70} 
& 40.21\tpms{0.56} 
& 78.73\tpms{0.15} 
& 91.39\tpms{0.13}
\\
& + no bound on $k$
& \better{57.06\tpms{0.62}} 
& \better{40.89\tpms{0.65}}
& \better{79.70\tpms{0.11}} 
& \better{91.61\tpms{0.13}} 
\\
& + norm
& -\tpms{-} 
& -\tpms{-} 
& 79.33\tpms{0.10} 
& 92.16\tpms{0.15}
\\
& + MLP
& 70.07\tpms{0.74} 
& 63.87\tpms{0.48} 
& 79.83\tpms{0.14} 
& 91.96\tpms{0.12}
\\
& Full spectrum
& \better{59.63\tpms{0.65}} 
& \better{52.27\tpms{0.40}}   
& \better{79.63\tpms{0.14}} 
& \better{91.53\tpms{0.15}} 
\\
\rowcolor{tablebg_bts}
& BTS
& \better{73.90\tpms{0.53}} 
& \better{65.04\tpms{0.53}}
& \better{79.42\tpms{0.12}} 
& \better{92.15\tpms{0.11}} 
\\
\noalign{\vskip-\aboverulesep}
\midrule
GraphGPS
& Linear, $k\leq 16$
& 60.92\tpms{0.80} 
& 43.43\tpms{0.46} 
& 77.67\tpms{0.16} 
& 91.64\tpms{0.15} \\
& + no bound on $k$
& \better{64.67\tpms{0.94}} 
& \better{47.12\tpms{1.33}}
& \better{77.40\tpms{0.10}} 
& \better{91.60\tpms{0.14}} 
\\
& + norm
& 68.8\tpms{0.67} 
& 57.67\tpms{0.31} 
& 78.92\tpms{0.12} 
& 91.96\tpms{0.07} \\
& + MLP
& 70.24\tpms{0.66} 
& 63.40\tpms{0.37} 
& 78.68\tpms{0.10} 
& 91.80\tpms{0.13} \\
& Full spectrum
& \better{59.14\tpms{0.62}}  
& \better{42.88\tpms{0.56}} 
& \better{77.42\tpms{0.22}}    
& \better{91.24\tpms{0.13}}   
\\
\rowcolor{tablebg_bts}
& BTS
& \better{73.36\tpms{0.36}} 
& \better{66.36\tpms{0.49}}
& \better{79.47\tpms{0.11}} 
& \better{92.13\tpms{0.15}} 
\\
\noalign{\vskip-\aboverulesep}
\bottomrule
\end{tabular}
}
\end{table}

\section{Comparison with Other Position Encodings}
\label{app:pe_comparison}

We next compare BTS against position encodings other than truncated Laplacian eigenvectors.
To do so, we train GT with SignNet \citep{lim2022sign}, which applies a sign-invariant network to the eigenvectors, and with random-walk position encodings (RWPE) \citep{dwivedi2022graph}, keeping the backbone fixed.
As shown in \cref{tab:pe_comparison}, GT\bts achieves the best result on 11 of 12 datasets, and on the remaining one, filtered Squirrel, all three variants are within one SEM.
The gap is largest on heterophilic graphs: on Squirrel, SignNet improves GT from 34.70\% to 39.48\%, whereas GT\bts reaches 65.06\%.
SignNet and RWPE also run out of memory on ogbn-arXiv, and RWPE on Physics.

\begin{table}[h]
\caption{
\footnotesize
\textbf{Comparison with other position encodings.}
Node classification accuracy (\%) of GT with low-frequency Laplacian eigenvectors, SignNet \citep{lim2022sign}, RWPE \citep{dwivedi2022graph}, and BTS on heterophilic (top) and homophilic (bottom) benchmarks. Tolokers reports AU-ROC.
Models reproduced by us are marked by $\dagger$, and OOM denotes an out-of-memory error.
Results are reported as mean $\pm$ SEM over 10 splits, except for WikiCS, which has 20 splits. The best result in each column is in bold.
}
\label{tab:pe_comparison}
\vspace{1mm}
\centering
\resizebox{0.9\textwidth}{!}{
\setlength{\tabcolsep}{15pt}
\setlength{\extrarowheight}{0.5mm}
\begin{tabular}{lllllll}
\toprule
\textbf{Model}
& \textbf{Chameleon}
& \textbf{Squirrel}
& \textbf{Chameleon (filt.)}
& \textbf{Squirrel (filt.)}
& \textbf{Tolokers}
& \textbf{Ratings}
\\
\midrule
GT$^\dagger$
& 50.48\tpms{0.66} & 34.70\tpms{0.56} & 38.07\tpms{1.02} & 39.86\tpms{0.62} & 80.30\tpms{0.29} & 49.02\tpms{0.19}
\\
GT\textsubscript{SignNet}$^\dagger$
& 56.49\tpms{0.69} & 39.48\tpms{0.43} & 42.94\tpms{0.74} & \textbf{41.14}\tpms{0.64} & 79.20\tpms{0.19} & 40.59\tpms{0.22}
\\
GT\textsubscript{RWPE}$^\dagger$
& 51.71\tpms{0.51} & 36.14\tpms{0.45} & 43.28\tpms{0.87} & 40.72\tpms{0.67} & 78.90\tpms{0.15} & 44.37\tpms{0.19}
\\
\rowcolor{tablebg_bts}
\textbf{GT\textsubscript{BTS}}
& \textbf{73.51}\tpms{0.35} & \textbf{65.06}\tpms{0.61} & \textbf{45.92}\tpms{0.79} & 40.46\tpms{0.71} & \textbf{84.45}\tpms{0.21} & \textbf{50.37}\tpms{0.15}
\\
\bottomrule
\addlinespace[5mm]
\toprule
\textbf{Model}
& \textbf{Physics}
& \textbf{CS}
& \textbf{Photo}
& \textbf{Computers}
& \textbf{WikiCS}
& \textbf{ogbn-arXiv}
\\
\midrule
GT$^\dagger$
& 96.02\tpms{0.06} & 94.66\tpms{0.14} & 91.59\tpms{0.22} & 85.65\tpms{0.19} & 72.91\tpms{0.13} & 55.68\tpms{0.12}
\\
GT\textsubscript{SignNet}$^\dagger$
& 96.10\tpms{0.06} & 94.73\tpms{0.13} & 90.53\tpms{0.19} & 86.85\tpms{0.17} & 72.21\tpms{0.17} & OOM
\\
GT\textsubscript{RWPE}$^\dagger$
& OOM & 94.80\tpms{0.12} & 91.73\tpms{0.15} & 86.22\tpms{0.12} & 73.25\tpms{0.13} & OOM
\\
\rowcolor{tablebg_bts}
\textbf{GT\textsubscript{BTS}}
& \textbf{96.92}\tpms{0.05} & \textbf{95.55}\tpms{0.13} & \textbf{95.95}\tpms{0.15} & \textbf{91.52}\tpms{0.17} & \textbf{78.94}\tpms{0.06} & \textbf{70.30}\tpms{0.04}
\\
\bottomrule
\end{tabular}
}
\end{table}

\section{Statistical Comparison of Spectral Heuristics}
\label{app:heuristics_welch}

We extend the eigenvector selection ablation in \cref{sec:ablations} (\cref{tab:abla_selection}) to eight datasets and rank the variants on each dataset with pairwise one-sided Welch's t-tests (\cref{tab:abla_selection_welch}).
The four fixed heuristics are introduced by us solely for this analysis. Low-only is the closest to prior work, which also keeps the lowest frequencies, but it uses our encoder and a larger $k$.
The results confirm the trend in the main text: no fixed heuristic is consistently the best, with high-only leading on 4 of 8 datasets, low-only on 3, and low+med+high on filtered Squirrel.
Choosing the right heuristic would therefore require knowing in advance where the class-relevant signal lies in the spectrum of each graph.
In contrast, BTS ranks first, alone or tied, on all 8 datasets and has the best average rank (1.00), which suggests that selecting eigenvectors from the data removes the need to make this choice by hand.

\begin{table}
\caption{
\footnotesize
\textbf{Performance across different spectral heuristics.}
Ablation study on the heuristic used for selecting eigenvectors. For all variants, $k$ is tuned with no upper bound. Results are reported as mean $\pm$ standard error of the mean (SEM) over 10 splits, except for WikiCS, which has 20 splits. Rankings are determined by pairwise one-sided Welch's t-tests ($\alpha=0.05$) using standard competition (1224) ranking, with tied variants assigned the same rank. Average rank is computed across all datasets. The \topone{top-1\textsuperscript{st}}, \toptwo{top-2\textsuperscript{nd}}, and \topthree{top-3\textsuperscript{rd}} results are highlighted.
}
\label{tab:abla_selection_welch}
\centering
\setlength{\tabcolsep}{3pt}
\setlength{\extrarowheight}{0.5mm}
\resizebox{0.9\columnwidth}{!}{
\begin{tabular}{lllllllll>{}R}
\toprule
\textbf{Ablation}
& \textbf{Chameleon}
& \textbf{Squirrel}
& \textbf{Chameleon (filt.)}
& \textbf{Squirrel (filt.)}
& \textbf{WikiCS}
& \textbf{Computers}
& \textbf{Photo}
& \textbf{Tolokers}
& \textbf{Avg. Rank}
\\
\specialrule{.8pt}{1pt}{1pt}
Low-only
& 67.83\tpms{0.58} & \toptwo{62.91\tpms{0.33}} & \topone{45.34\tpms{1.30}} & \toptwo{40.02\tpms{0.50}} & \toptwo{78.46\tpms{0.13}} & \topone{91.26\tpms{0.13}} & 94.46\tpms{0.15} & \toptwo{83.91\tpms{0.17}} & \topthree{2.25}
\\
High-only
& \topone{72.79\tpms{0.43}} & \toptwo{63.22\tpms{0.55}} & \topone{45.67\tpms{1.11}} & \topone{40.66\tpms{0.65}} & 73.45\tpms{0.09} & 89.80\tpms{0.17} & \topone{95.79\tpms{0.16}} & 80.15\tpms{0.20} & 2.38
\\
Low + High
& \toptwo{72.50\tpms{0.29}} & \toptwo{63.19\tpms{0.47}} & \topone{45.22\tpms{1.13}} & \toptwo{40.15\tpms{0.77}} & \toptwo{78.37\tpms{0.12}} & \toptwo{90.99\tpms{0.16}} & \topthree{95.05\tpms{0.15}} & \topthree{83.23\tpms{0.20}} & \toptwo{2.12}
\\
Low + Med. + High
& 66.51\tpms{0.59} & 44.66\tpms{0.50} & \topone{44.80\tpms{1.43}} & \topone{41.69\tpms{0.33}} & 75.38\tpms{0.13} & 89.79\tpms{0.10} & 94.48\tpms{0.17} & 79.42\tpms{0.33} & 3.50
\\
\rowcolor{tablebg_bts}
BTS
& \topone{73.51\tpms{0.35}} & \topone{65.06\tpms{0.61}} & \topone{45.92\tpms{0.79}} & \topone{40.46\tpms{0.71}} & \topone{78.94\tpms{0.06}} & \topone{91.52\tpms{0.17}} & \topone{95.95\tpms{0.15}} & \topone{84.45\tpms{0.21}} & \cellcolor{tablebg_avgrank_bts}\topone{1.00}
\\
\specialrule{.4pt}{1pt}{1pt}
\end{tabular}
}
\end{table}

\section{BTS-512 on More Datasets}
\label{app:bts_k_all}
\begin{figure}[t]
    \centering
    \includegraphics[width=\textwidth]{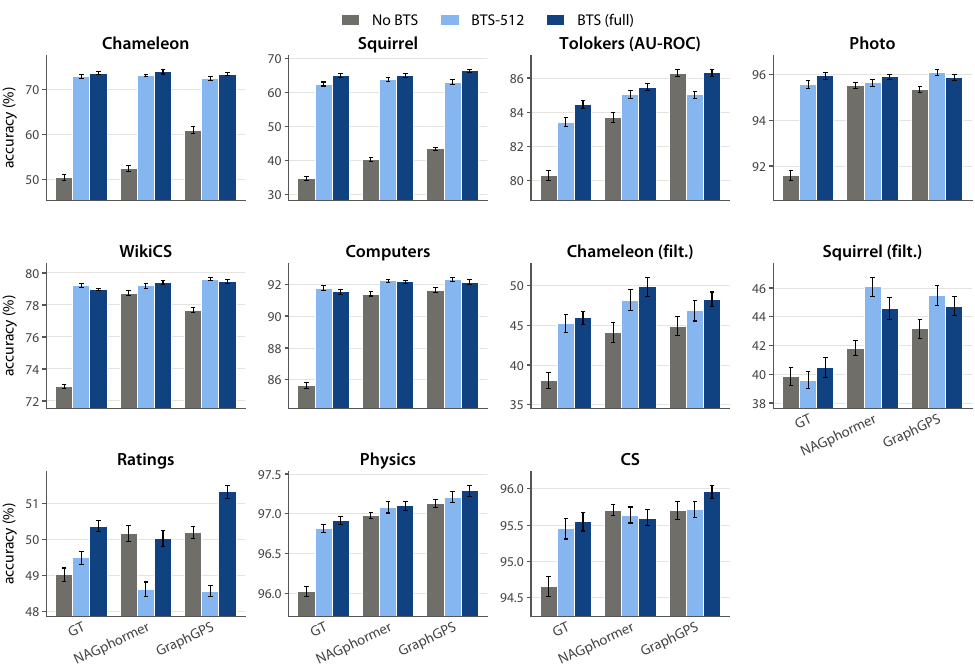}
    \caption{\textbf{BTS with a restricted candidate pool on 11 datasets.} Bars show mean $\pm$ SEM over splits, and y-axes do not start at zero.}
    \label{fig:bts_k_bars_all}
\end{figure}

In \cref{sec:bts_k}, we evaluate BTS-512 on eight datasets (\cref{fig:bts_k_bars}).
Here, we extend this figure to 11 datasets (\cref{fig:bts_k_bars_all}).

\section{Performance of BTS in label-scarce settings}
\label{app:few_shot}

\begin{figure}[t]
\centering
\includegraphics[width=\textwidth]{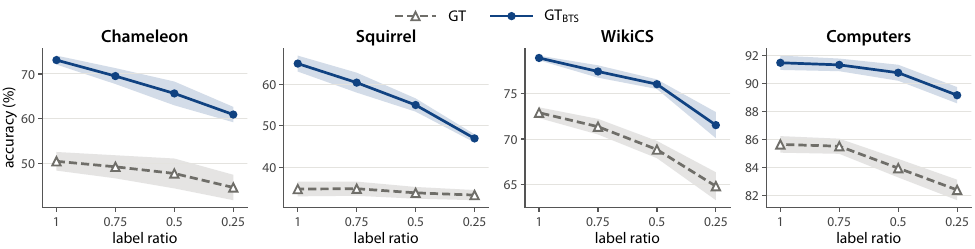}
\caption{\footnotesize { Comparison of GT and GT\bts in the label-scarce setting. GT\bts consistently outperforms GT despite decreasing label budgets, confirming the robustness of BTS-based eigenvector selection.
}
}
\label{fig:few_shot}
\end{figure}

{In this experiment, we investigate whether BTS remains effective when the number of available labels is severely limited. We subsample the training labels at four different ratios and evaluate GT and GT\bts under identical budget constraints across four datasets. As shown in Figure \ref{fig:few_shot}, reducing label availability lowers accuracy for both methods, which is expected in few-shot settings. Nonetheless, GT\bts consistently outperforms GT across all datasets and label ratios. BTS eigenvector selection performs better than low-frequency truncation even with few labels.}

\section{Proofs}
\subsection{Proof of \cref{theorem:class_wise_block_form}}
\label{proof:class_wise_block_form}

We use the notation of \cref{sec:optimal_attn}. The latent of node $i$ is $\vz_i = \sum_j A_{ij}\vx_j$, and $\ell(\vu, y) = -u_y + \operatorname{lse}(\vu)$ with $\operatorname{lse}(\vu) := \log\sum_{l=1}^c e^{u_l}$. Let $\vmu_l$ and $\mSigma_l$ be the mean and covariance of $\mathcal{D}_l$. Let $n_l \ge 1$ be the number of nodes in class $l$, let $\mS := \mY^\top\mY = \operatorname{diag}(n_1, \ldots, n_c)$, and let $\mP := \mY\mS^{-1}\mY^\top$, so that $P_{ij} = 1/n_{y_i}$ if $y_i = y_j$ and $P_{ij} = 0$ otherwise. Then $\mP\mA\mP = \mY\mM_A\mY^\top$. The expected loss $F$ is finite, because $0 \le \ell(\vu,y) \le 2\|\vu\|_\infty + \log c$ and $\mathbb{E}\|\vz_i\| \le \sum_j |A_{ij}|\,\mathbb{E}\|\vx_j\| < \infty$.

\begin{proof}
Let $\mathcal{G}$ be the set of $n\times n$ permutation matrices that only reorder nodes within their own class. For $\bm{\Pi} \in \mathcal{G}$ we write $\pi$ for its permutation, so that row $i$ of $\bm{\Pi}\mB$ is row $\pi(i)$ of $\mB$, and $y_{\pi(i)} = y_i$ for all $i$. The set $\mathcal{G}$ is a group.

\textbf{Part (i).} Fix $\mW_C$ and write $F(\mA)$ for $F(\mA,\mW_C)$.

\emph{Step 1: permuting rows within a class does not change the loss.}
Let $\bm{\Pi} \in \mathcal{G}$. Row $i$ of $\bm{\Pi}\mA\mX$ is $\vz_{\pi(i)}$, so for every $\mX$
\[
\mathcal{L}_{\text{Xent}}(\bm{\Pi}\mA,\mW_C)
= \sum_{i} \ell(\mW_C\vz_{\pi(i)},\, y_i)
= \sum_{i} \ell(\mW_C\vz_{\pi(i)},\, y_{\pi(i)})
= \mathcal{L}_{\text{Xent}}(\mA,\mW_C),
\]
where the second equality uses $y_{\pi(i)} = y_i$ and the third re-indexes the sum.

\emph{Step 2: permuting columns within a class does not change the expected loss.}
Let $\bm{\Pi}' \in \mathcal{G}$ with permutation $\sigma$. Then $(\mA\bm{\Pi}')\mX = \mA(\bm{\Pi}'\mX)$, and the rows of $\bm{\Pi}'\mX$ are $\vx_{\sigma(1)},\ldots,\vx_{\sigma(n)}$. These rows are independent and $\vx_{\sigma(i)} \sim \mathcal{D}_{y_{\sigma(i)}} = \mathcal{D}_{y_i}$, so $\bm{\Pi}'\mX$ has the same distribution as $\mX$. The loss depends on $\mA$ and $\mX$ only through $\mA\mX$, so $\mathcal{L}_{\text{Xent}}(\mA\bm{\Pi}',\mW_C)$ has the same distribution as $\mathcal{L}_{\text{Xent}}(\mA,\mW_C)$. Hence
\[
F(\mA\bm{\Pi}') = \E\bigl[\mathcal{L}_{\text{Xent}}(\mA\bm{\Pi}',\mW_C)\bigr] = \E\bigl[\mathcal{L}_{\text{Xent}}(\mA,\mW_C)\bigr] = F(\mA).
\]
Together with Step 1, $F(\bm{\Pi}\mA\bm{\Pi}') = F(\mA)$ for all $\bm{\Pi},\bm{\Pi}' \in \mathcal{G}$.

\emph{Step 3: the average over $\mathcal{G}$ is $\mP$.}
Entry $(i,j)$ of $\bm{\Pi}$ is $1$ if $\pi(i) = j$ and $0$ otherwise. If $\pi$ is drawn uniformly from $\mathcal{G}$, then $\pi(i)$ is uniform over the $n_{y_i}$ nodes of class $y_i$. So $\Pr[\pi(i) = j] = P_{ij}$, that is,
\[
\frac{1}{|\mathcal{G}|}\sum_{\bm{\Pi}\in\mathcal{G}} \bm{\Pi} = \mP,
\qquad\text{and therefore}\qquad
\frac{1}{|\mathcal{G}|^2}\sum_{\bm{\Pi},\bm{\Pi}'\in\mathcal{G}} \bm{\Pi}\mA\bm{\Pi}' = \mP\mA\mP.
\]

\emph{Step 4: convexity.}
For a fixed $\mX$, each $\vz_i$ is linear in $\mA$ and $\ell(\cdot, y)$ is convex, because $\operatorname{lse}$ is convex. So $\mathcal{L}_{\text{Xent}}(\cdot,\mW_C)$ is convex in $\mA$, and so is $F$. Jensen's inequality for the finite average in Step 3, followed by Steps 1 and 2, gives
\[
F(\mP\mA\mP)
\le \frac{1}{|\mathcal{G}|^2}\sum_{\bm{\Pi},\bm{\Pi}'\in\mathcal{G}} F(\bm{\Pi}\mA\bm{\Pi}')
= F(\mA).
\]
Finally, $\mP\mA\mP = \mY\bigl(\mS^{-1}\mY^\top\mA\mY\mS^{-1}\bigr)\mY^\top = \mY\mM_A\mY^\top$, and
$(\mM_A)_{lm} = \frac{1}{n_l n_m}\sum_{i:\,y_i=l}\;\sum_{j:\,y_j=m} A_{ij}$.
If $\mA \in \mathcal{S}$, then each $\bm{\Pi}\mA\bm{\Pi}'$ is in $\mathcal{S}$, since permuting rows and columns keeps the entries nonnegative and the row sums equal to one. Since $\mathcal{S}$ is convex, their average $\mP\mA\mP$ is in $\mathcal{S}$ as well.

\textbf{Part (ii).}
Let $(\mA^*,\mW_C^*)$ be a minimizer of $F$ over $\mathcal{S}\times\mathbb{R}^{c\times d}$. For all $\bm{\Pi},\bm{\Pi}'\in\mathcal{G}$, Steps 1 and 2 give $F(\bm{\Pi}\mA^*\bm{\Pi}',\mW_C^*) = F(\mA^*,\mW_C^*)$, so $\bm{\Pi}\mA^*\bm{\Pi}' \in \mathcal{S}$ is also a minimizer of $F(\cdot,\mW_C^*)$ over $\mathcal{S}$. If this minimizer is unique, then $\bm{\Pi}\mA^*\bm{\Pi}' = \mA^*$ for all $\bm{\Pi},\bm{\Pi}'$, and averaging over $\mathcal{G}$ gives $\mA^* = \mP\mA^*\mP = \mY\mM\mY^\top$. It remains to show uniqueness, which takes two steps.

\emph{Step 5: if the rows of $\mW_C$ are not all equal, then $F(\cdot,\mW_C)$ is strictly convex on $\mathcal{S}$, so it has at most one minimizer over $\mathcal{S}$.}
We first look at $\ell$ along a line. For $\vu, \vh \in \mathbb{R}^c$, the second derivative of $t \mapsto \ell(\vu + t\vh, y)$ is the variance of the entries of $\vh$ under the probabilities $\operatorname{softmax}(\vu + t\vh)$. These probabilities are all positive, so the variance is positive unless $\vh$ is a multiple of $\vone$. Hence $\ell(\cdot, y)$ is strictly convex along every direction that is not a multiple of $\vone$.

Now let $\mA \ne \mA'$ in $\mathcal{S}$, and pick a node $i$ such that rows $i$ of $\mA$ and $\mA'$ differ. Between $\mA$ and $\mA'$, the logits of node $i$ change by
\[
\vh := \mW_C\sum_j (A'_{ij} - A_{ij})\,\vx_j.
\]
Let $\vw_r^\top \ne \vw_s^\top$ be two different rows of $\mW_C$. Since the $\vx_j$ are independent,
\[
\operatorname{Var}(h_r - h_s) = \sum_j (A'_{ij} - A_{ij})^2\,(\vw_r - \vw_s)^\top\mSigma_{y_j}(\vw_r - \vw_s) > 0,
\]
because at least one coefficient is nonzero and every $\mSigma_l$ is positive definite. So with positive probability $h_r \ne h_s$, and $\vh$ is not a multiple of $\vone$. On this event the loss of node $i$ is strictly convex between $\mA$ and $\mA'$, and in all other cases the loss of each node is convex. Taking expectations, $F(\cdot,\mW_C)$ is strictly convex.

\emph{Step 6: the rows of $\mW_C^*$ are not all equal.}
If they were all equal, all logits of a node would be equal, and $F(\mA^*,\mW_C^*) = n\log c$. We show that some pair in $\mathcal{S}\times\mathbb{R}^{c\times d}$ does better. At $\mW_C = \mathbf{0}$ the loss is also $n\log c$, and the gradient is
\[
\nabla_{\mW_C}F(\mA,\mathbf{0}) = \sum_i \bigl(\tfrac1c\vone - \ve_{y_i}\bigr)\,\E[\vz_i]^\top,
\]
where $\ve_l$ is the $l$-th standard basis vector. Differentiating under $\E$ is allowed because the gradient of the loss of node $i$ has norm at most $2\|\vz_i\|_2$, and $\E\|\vz_i\|_2 < \infty$.

The class means are not all equal, so there are nodes $j$ and $j'$ with $\vmu_{y_j} \ne \vmu_{y_{j'}}$. Take two matrices in $\mathcal{S}$ that differ only in one row $i$: the first puts all of the weight of row $i$ on node $j$, and the second puts all of it on node $j'$. Their gradients differ by
\[
\bigl(\tfrac1c\vone - \ve_{y_i}\bigr)(\vmu_{y_{j'}} - \vmu_{y_j})^\top \ne \mathbf{0},
\]
so at least one of the two gradients is nonzero. For that matrix, a small step from $\mW_C = \mathbf{0}$ against the gradient gives a loss below $n\log c$, which contradicts the optimality of $(\mA^*,\mW_C^*)$. This is the only place where we use that the class means are not all equal.

Together, Steps 5 and 6 show that $F(\cdot,\mW_C^*)$ has at most one minimizer, which completes the proof.
\end{proof}

\paragraph{Remark.} Steps 1 and 4 alone give $\mathcal{L}_{\text{Xent}}(\mP\mA,\mW_C) \le \mathcal{L}_{\text{Xent}}(\mA,\mW_C)$ for every $\mX$, since $\mP\mA$ is the average of $\bm{\Pi}\mA$ over $\mathcal{G}$. So averaging the rows of $\mA$ within each class never increases the loss, even on a single draw of $\mX$, and the expectation is needed only to average the columns (Step 2). Part (i) uses nothing about $\ell$ except convexity in the logits, and part (ii) does not claim that a minimizer exists. Steps 1--5 use only two properties of $\mathcal{S}$: it is convex, and $\bm{\Pi}\mA\bm{\Pi}' \in \mathcal{S}$ whenever $\mA \in \mathcal{S}$ and $\bm{\Pi},\bm{\Pi}' \in \mathcal{G}$. The theorem therefore also holds for the matrices in $\mathcal{S}$ with positive entries, which are exactly the outputs of a row-wise softmax. In Step 6, replace each of the two matrices $\mA$ by $(1-\eta)\mA + \tfrac{\eta}{n}\vone\vone^\top$ for some $\eta \in (0,1)$, which only scales the difference of the gradients by $1-\eta$.

\subsection{Proof of \cref{theorem:eig_selection}}
\label{proof:eig_selection}

\begin{proof}[Proof of \cref{theorem:eig_selection}]
Fix $\mathcal{I}$ and write $\mE$ for $\mE_{\mathcal{I}}$. Let $\mB \in \mathbb{R}^{c\times c}$ with $\|\mB\|_2 \le \beta$.

\emph{Step 1: splitting the error in the logits.}
Let $\mQ := \mV_{\mathcal{I}}\mV_{\mathcal{I}}^\top$, the orthogonal projector onto the span of the selected eigenvectors, so that $\mE = (\mI - \mQ)\mY$. Since $\mV_{\mathcal{I}}$ has orthonormal columns, the logits $\mV_{\mathcal{I}}\mW\mV_{\mathcal{I}}^\top$ are closest to $\mY\mB\mY^\top$ in Frobenius norm at $\mW = \mV_{\mathcal{I}}^\top\mY\mB\mY^\top\mV_{\mathcal{I}}$, where they equal $\mQ\mY\mB\mY^\top\mQ$. The error in the logits is
\begin{align*}
\mY\mB\mY^\top - \mQ\mY\mB\mY^\top\mQ
&= (\mI - \mQ)\mY\mB\mY^\top + \mQ\mY\mB\mY^\top(\mI - \mQ) \\
&= \mE\mB\mY^\top + \mQ\mY\mB\mE^\top.
\end{align*}

\emph{Step 2: an upper bound on $\Delta(\mathcal{I})$.}
The columns of the first term are orthogonal to the selected eigenvectors, and the columns of the second term are in their span. The two terms are therefore orthogonal in the Frobenius inner product, and their squared norms add. Since $\mY^\top\mY = \operatorname{diag}(n_1,\ldots,n_c)$, we have $\|\mQ\mY\|_2 \le \|\mY\|_2 = \sqrt{n_{\max}}$. This gives
\begin{align*}
\bigl\|\mQ\mY\mB\mY^\top\mQ - \mY\mB\mY^\top\bigr\|_F^2
&= \|\mE\mB\mY^\top\|_F^2 + \|\mQ\mY\mB\mE^\top\|_F^2 \\
&\le \|\mE\|_F^2\,\|\mB\|_2^2\,\bigl(\|\mY\|_2^2 + \|\mQ\mY\|_2^2\bigr)
\le 2 n_{\max}\,\beta^2\,\|\mE\|_F^2.
\end{align*}
The right-hand side does not depend on $\mB$, so $\Delta(\mathcal{I}) \le \beta\sqrt{2n_{\max}}\,\|\mE\|_F$.

\emph{Step 3: a lower bound on $\Delta(\mathcal{I})$.}
Take $\mB = \beta\mI$. Let $\mN := \mY^\top\mY$ and $\mG := \mE^\top\mE = \mY^\top(\mI - \mQ)\mY$, so that $\mY^\top\mQ\mY = \mN - \mG$. Both $\mG$ and $\mN - \mG$ are positive semidefinite. Since $\mQ\mY\mY^\top\mQ$ is an orthogonal projection of $\mY\mY^\top$ in the Frobenius inner product,
\begin{align*}
\bigl\|\mY\mY^\top - \mQ\mY\mY^\top\mQ\bigr\|_F^2
&= \|\mY\mY^\top\|_F^2 - \|\mQ\mY\mY^\top\mQ\|_F^2
= \operatorname{tr}(\mN^2) - \operatorname{tr}\bigl((\mN - \mG)^2\bigr) \\
&= \operatorname{tr}(\mN\mG) + \operatorname{tr}\bigl((\mN - \mG)\mG\bigr)
\ge \operatorname{tr}(\mN\mG)
\ge n_{\min}\operatorname{tr}(\mG) = n_{\min}\|\mE\|_F^2,
\end{align*}
where the first inequality holds because the trace of a product of two positive semidefinite matrices is nonnegative. So $\Delta(\mathcal{I}) \ge \beta\sqrt{n_{\min}}\,\|\mE\|_F$.

\emph{Step 4: the error with no eigenvectors.}
With no eigenvectors selected, the logits are zero, so $\Delta(\emptyset) = \sup_{\|\mB\|_2 \le \beta}\|\mY\mB\mY^\top\|_F$. Every row and column of $\mB$ has norm at most $\|\mB\|_2 \le \beta$, and $n_l n_m \le \tfrac12(n_l^2 + n_m^2)$, so
\[
\|\mY\mB\mY^\top\|_F^2 = \sum_{l,m} n_l n_m B_{lm}^2
\le \tfrac12\sum_l n_l^2 \sum_m B_{lm}^2 + \tfrac12\sum_m n_m^2 \sum_l B_{lm}^2
\le \beta^2\sum_l n_l^2,
\]
with equality at $\mB = \beta\mI$. Hence $\Delta(\emptyset) = \beta\sqrt{\sum_l n_l^2}$. Dividing the bounds of Steps 2 and 3 by $\Delta(\emptyset)$ gives the theorem.
\end{proof}

\subsection{Proof of \cref{corollary:eig_selection}}
\label{proof:eig_selection_corollary}

\begin{proof}
The upper bound in \cref{theorem:eig_selection} depends on the selected eigenvectors only through $\|\mE_{\mathcal{I}}\|_F$, and it increases with $\|\mE_{\mathcal{I}}\|_F$. The eigenvectors are orthonormal, so $\mE_{\mathcal{I}} = \sum_{i \notin \mathcal{I}} \vv_i\vv_i^\top\mY$ and
\begin{equation}
\|\mE_{\mathcal{I}}\|_F^2 = \sum_{i \notin \mathcal{I}} \|\vv_i^\top\mY\|_2^2.
\end{equation}
Among all subsets of size $k$, this sum is smallest when $\mathcal{I}$ contains the $k$ eigenvectors with the largest $\|\vv_i^\top\mY\|_2^2$.

For the second claim, let $\mathcal{I}^*$ be this choice, and let $\mathcal{I}$ be any other subset of size $k$. Then $\|\mE_{\mathcal{I}^*}\|_F \le \|\mE_{\mathcal{I}}\|_F$, and the two bounds in \cref{theorem:eig_selection} give
\[
\frac{\Delta(\mathcal{I}^*)}{\Delta(\emptyset)}
\le \sqrt{\frac{2n_{\max}}{\sum_l n_l^2}}\,\|\mE_{\mathcal{I}^*}\|_F
\le \sqrt{\frac{2n_{\max}}{n_{\min}}}\,\sqrt{\frac{n_{\min}}{\sum_l n_l^2}}\,\|\mE_{\mathcal{I}}\|_F
\le \sqrt{\frac{2n_{\max}}{n_{\min}}}\,\frac{\Delta(\mathcal{I})}{\Delta(\emptyset)}.
\]
\end{proof}
\section{Baseline Sources}
\label{app:baseline_sources}

Baselines marked with $\dagger$ in \cref{tab:results_heterophilic,tab:results_homophilic} are run by us on the same splits as the BTS models. For GT, NAGphormer and GraphGPS, we use the tuning procedure described in \cref{app:hp_spaces}. For Polyformer, Polynormer, CoBformer and Specformer, we use the official implementations and also tune their hyperparameters on the validation set.

\subsection{Heterophilic Datasets}

We use four real-world datasets with graphs that have a homophily level $\leq 0.30$: Chameleon and Squirrel~\citep{rozemberczki2021multi}, as well as Ratings and Tolokers~\citep{platonov2023critical}. We also use the filtered versions of Chameleon and Squirrel, where duplicate nodes are removed~\citep{platonov2023critical}. Key statistics for these datasets are listed in \cref{tab:heterophilic_datasets}. We follow the experimental setup in \citet{Pei2020Geom-GCN} for Chameleon and Squirrel, and for their filtered versions, Ratings and Tolokers, we adopt the setup described in \citet{platonov2023critical}, using the 10 train/validation/test splits provided.

In \cref{tab:results_heterophilic}, the results for GCN, GraphSAGE, GAT and H\textsubscript{2}GCN on Chameleon and Squirrel have been sourced from \citet{azabou2023half}. On the filtered versions, H\textsubscript{2}GCN is from \citet{platonov2023critical} and the other three are from \citet{luo2024classicgnnsstrongbaselines}. Similarly, the results of these four models on Ratings and Tolokers are sourced from \citet{platonov2023critical}. The results for NodeFormer and SGFormer \citep{wu2023sgformer} on Ratings are from \citet{luo2024classicgnnsstrongbaselines}, and NodeFormer on Tolokers is from \citet{shirzad2024even}.

\begin{table*}[h]
\caption{Statistics of heterophilic datasets used in our experiments.}
\label{tab:heterophilic_datasets}
\begin{center}
\begin{small}
\begin{tabular}{lcccc}
\toprule
Dataset & Nodes & Edges & Classes & Homophily Ratio \\
\midrule
Chameleon  & 2,277   & 31,421    & 5    & 0.23 \\
Squirrel   & 5,201   & 198,493   & 5    & 0.22 \\
Chameleon (filt.)  & 890   & 8,854    & 5    & 0.24 \\
Squirrel (filt.)   & 2,223   & 46,998   & 5    & 0.21 \\
Tolokers   & 11,758  & 519,000   & 2   & 0.09 \\
Ratings    & 24,492  & 93,050    & 5   & 0.14 \\
\bottomrule
\end{tabular}
\end{small}
\end{center}
\vskip -0.1in
\end{table*}

\begin{table*}[h]
\caption{Statistics of homophilic datasets used in our experiments.}
\label{tab:homophilic_datasets}
\begin{center}
\begin{small}
\begin{tabular}{lcccc}
\toprule
Dataset & Nodes & Edges & Classes & Homophily Ratio \\
\midrule
Physics          & 34,493  & 247,962   & 5    & 0.92 \\
CS               & 18,333  & 81,894    & 15   & 0.83 \\
Photo            & 7,650   & 119,081   & 8    & 0.84 \\
Computers        & 13,752  & 245,861   & 10   & 0.79 \\
WikiCS           & 11,701  & 216,123   & 10   & 0.66 \\
ogbn-arXiv       & 169,343 & 1,166,243 & 40   & 0.65 \\
\bottomrule
\end{tabular}
\end{small}
\end{center}
\vskip -0.1in
\end{table*}

\subsection{Homophilic Datasets}

We use six real-world datasets: Amazon Computers and Amazon Photos~\citep{mcauley2015image}, Coauthor CS and Coauthor Physics~\citep{sinha2015overview}, WikiCS~\citep{mernyei2022wikics}, and ogbn-arXiv~\citep{hu2020open}. Key statistics for these datasets are listed in \cref{tab:homophilic_datasets}. The experimental setup follows that of \mbox{\citet{shirzad2024even}}, where the datasets are split into development and test sets. All hyperparameter tuning is performed on the development set, and the best models are subsequently evaluated on the test set.

We use a 60:20:20 train/validation/test split for the Amazon and Coauthor datasets, and the standard splits for WikiCS and ogbn-arXiv. The results for NodeFormer, SGFormer, Exphormer and SpExphormer in \cref{tab:results_homophilic} are taken from \citet{shirzad2024even} and \citet{luo2024classicgnnsstrongbaselines}.

\paragraph{Classic GNN baselines on homophilic graphs.}
For GCN, GAT, and GraphSAGE, we use the tuned implementations of \citet{luo2024classicgnnsstrongbaselines}, which add residual connections, normalization, and dropout to these models.
However, the evaluation protocol in their official code differs from ours in two ways.
First, on CS, Computers, Photo, and Physics, every run uses the same single train/validation/test split, whereas we report results over 10 random splits.
Second, their results are averaged over 3 runs rather than 10, so on WikiCS only 3 of the 20 standard splits are used.
As a result, their published numbers are not directly comparable to the other results in \cref{tab:results_homophilic}.
We therefore rerun the three models with their official code after correcting both issues, and evaluate them on the same splits as all other models; these rows are marked with $\dagger$.
The rerun accuracies are 0.3 to 2.2 points lower than the published ones, with the largest drop on Computers (e.g., GCN decreases from $93.99\%$ to $92.25\%$).
For ogbn-arXiv, which has a single public split, we report the published numbers of \citet{luo2024classicgnnsstrongbaselines}.

\subsection{Long-Range Benchmark Datasets}

To evaluate the ability of models to capture long-range dependencies, we use the City-Networks benchmark~\citep{liang2025towards}, which consists of large-scale road network graphs derived from OpenStreetMap data. We focus on two representative cities, Paris and Shanghai, which feature grid-like topologies, low clustering coefficients, and large diameters. These characteristics make them particularly well-suited for studying long-range signal propagation. Key statistics for these datasets are provided in \cref{tab:city_network_datasets}.

Following the experimental protocol in~\citet{liang2025towards}, we perform transductive node classification using a 10:10:80 train/validation/test split. The node labels are defined by eccentricity-based quantiles, ensuring that the task inherently depends on information from distant nodes. 

\begin{table}[h]
\caption{Statistics of City-Networks datasets used in our experiments.}
\label{tab:city_network_datasets}
\begin{center}
\begin{small}
\begin{tabular}{lcccc}
\toprule
Dataset & Nodes & Edges & Classes & Homophily Ratio \\
\midrule
Paris     & 114,127 & 182,511  & 10  & 0.70 \\
Shanghai  & 183,917  & 262,092  & 10  & 0.75 \\
\bottomrule
\end{tabular}
\end{small}
\end{center}
\vskip -0.1in
\end{table}

%
\section{Additional Training Details}
\label{app:hp_spaces}

\paragraph{Optimizer.} We use the AdamW optimizer \citep{loshchilov2019decoupledweightdecayregularization} for all runs and fix the number of epochs to 200.
We additionally employ a linear-warmup-cosine-decay learning rate schedule. Linear warmup happens over 10 epochs (fixed), and cosine decay happens over the remaining 190 epochs (also fixed). All other hyperparameters are chosen by the tuning algorithm explained below.

\paragraph{Hyperparameter tuning.} We optimize hyperparameters using the Tree-structured Parzen Estimator (TPE) algorithm \cite{bergstra2011tpe}, as implemented in Optuna \cite{akiba2019optuna}. 
The complete hyperparameter space used in our experiments is detailed in \cref{tab:hp_space}.
The number of tuning trials is adjusted based on the size of each dataset: for graphs with up to 7,500 nodes, we perform 300 tuning trials; for graphs with up to 15,000 nodes, we allow 200 trials; and for larger graphs, we limit the number of trials to 100. 
Performing complete hyperparameter tuning on a machine with 4 $\times$ NVIDIA L40S GPUs takes 2--4 hours, depending on the size of the dataset.
Hyperparameters are selected based on validation-set performance, and all reported results correspond to test-set performance using the best configurations found. 
The scripts used for hyperparameter tuning are also included in our codebase.

\begin{table*}[h]
\caption{Complete hyperparameter search space for all model variants presented in this paper.}
\label{tab:hp_space}
\begin{center}
\begin{small}
\begin{sc}
\begin{tabular}{lccr}
\toprule
Hyperparameter & Search Space & Sampling type \\
\midrule
\multicolumn{2}{l}{\scriptsize Common parameters} \\
Learning rate & [$10^{-4}$, $10^{-1}$] & Logarithmic \\
Weight Decay & [$10^{-7}$, $10^{-2}$] & Logarithmic \\
Dropout & $[0, 0.5]$ & Linear \\
Attention Dropout & $[0, 0.5]$ & Linear \\
Window Length & $\{256, 512, 1024, 2048, 4096\}$ &  \\
Transformer Depth & $\{1, 2, \ldots, 8\}$ & Linear \\
Number of attention heads & $\{1, 2, 4, 8\}$ &  \\
\midrule
\multicolumn{2}{l}{\scriptsize Common for GT\btsnosp/NAGphormer\btsnosp/GraphGPS\bts} \\
Number of eigenvectors ($K$) & $\{4, 8, 16, \ldots, 8192\}$ &  \\
Pos. feature encoder - output dimension & $\{8, 16, 32, 64, 128\}$ &  \\
Pos. feature encoder - hidden dimension & $\{16, 32, 64, \ldots, 2048\}$ &  \\
Pos. feature encoder - \# hidden layers & $\{1, 2, 3, 4\}$ &  \\
Node feature encoder - output dimension & $\{8, 16, 32, 64, 128\}$ &  \\
Node feature encoder - hidden dimension & $\{16, 32, 64, 128\}$ &  \\
Node feature encoder - \# hidden layers & $\{1\}$ &  \\
\midrule
\multicolumn{2}{l}{\scriptsize Specific to GT} \\
Number of eigenvectors ($K$) & $\{4, 8, 16\}$ &  \\
Token dimension & $\{64, 128, 256, 512\}$ & \\
\midrule
\multicolumn{2}{l}{\scriptsize Specific to NAGphormer} \\
Number of eigenvectors ($K$) & $\{4, 8, 16\}$ &  \\
Token dimension & $\{64, 128, 256, 512\}$ & \\
Number of hops (same for NAGphormer\btsnosp) & $\{1, 2, 3, \ldots, 20\}$ & \\
\midrule
\multicolumn{2}{l}{\scriptsize Specific to GraphGPS} \\
Number of eigenvectors ($K$) & $\{4, 8, 16\}$ &  \\
LPE - number of layers & $\{1, 2, 3, \ldots, 8\}$ & \\
LPE - number of post-layers & $\{0, 1, 2, 3, 4\}$ & \\

\bottomrule
\end{tabular}
\end{sc}
\end{small}
\end{center}
\vskip -0.1in
\end{table*}
\section{Class-Label ESD Across Datasets}
\label{app:esd_all_datasets}
\begin{figure}[t]
    \centering
    \includegraphics[width=\textwidth]{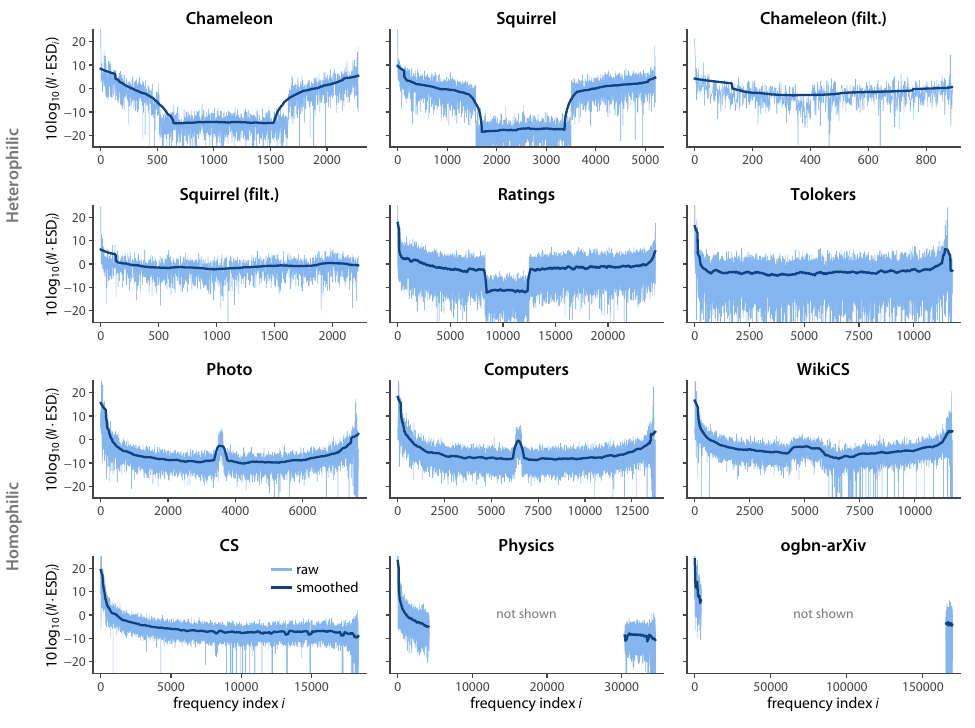}
    \caption{\textbf{ESD of the class labels for all heterophilic and homophilic datasets.} For Physics and ogbn-arXiv, we only show the 4096 lowest and 4096 highest frequencies.}
    \label{fig:esd_all_datasets}
\end{figure}

In \cref{sec:theory}, we show the ESD of the class labels on five graphs (\cref{fig:sed}).
Here, we extend this figure to all heterophilic and homophilic datasets (\cref{fig:esd_all_datasets}).

\section{Class-Label ESD and Attention Matrices}
\label{app:esd_attention}
\begin{figure}[p]
    \centering
    \includegraphics[width=0.92\textwidth]{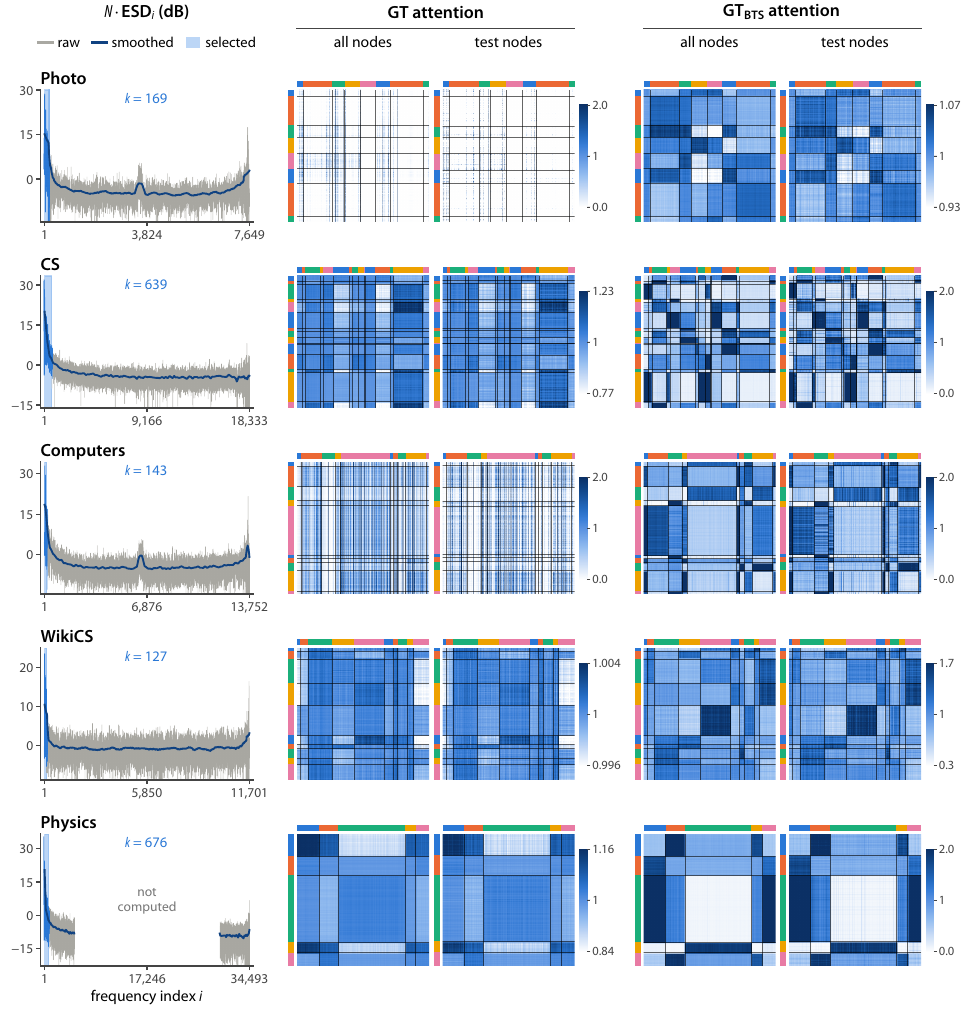}
    \caption{\textbf{ESD, selected eigenvectors and attention matrices on homophilic graphs.}
    \textit{Left:} ESD of the class labels (training and validation nodes), with the $k$ eigenvectors selected by BTS shaded in blue.
    \textit{Right:} Attention matrices of the first head in the last layer after softmax, with nodes sorted by class.}
    \label{fig:attn_esd_homophilic}
\end{figure}

\begin{figure}[p]
    \centering
    \includegraphics[width=0.92\textwidth]{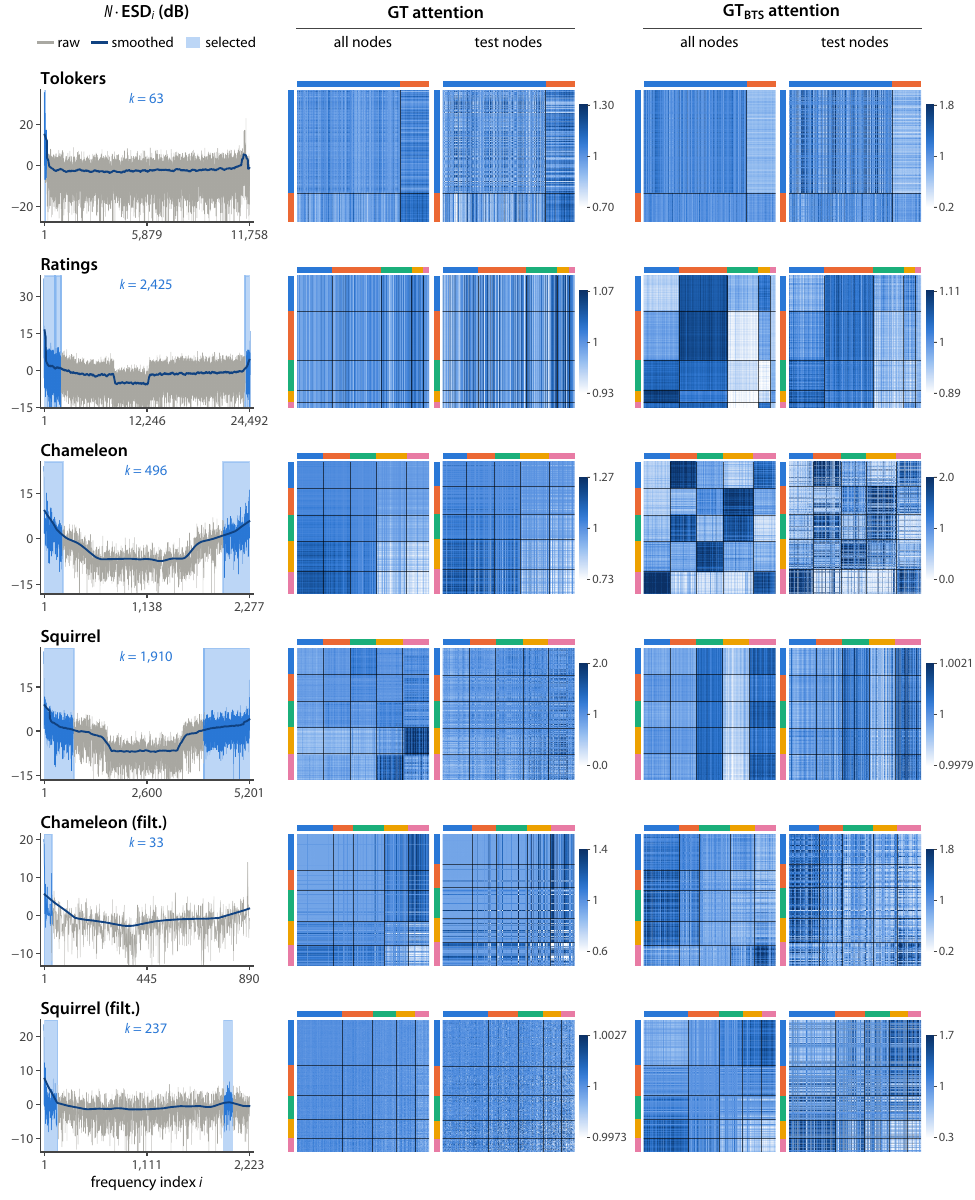}
    \caption{\textbf{ESD, selected eigenvectors and attention matrices on heterophilic graphs.}
    \textit{Left:} ESD of the class labels (training and validation nodes), with the $k$ eigenvectors selected by BTS shaded in blue.
    \textit{Right:} Attention matrices of the first head in the last layer after softmax, with nodes sorted by class.}
    \label{fig:attn_esd_heterophilic}
\end{figure}

We show how much of the spectrum is used by GT\textsubscript{BTS} on the homophilic (\cref{fig:attn_esd_homophilic}) and heterophilic (\cref{fig:attn_esd_heterophilic}) datasets.
The eigenvectors selected by BTS (\cref{alg:selection}) are highlighted in blue on the class-label ESD, next to the attention matrices of GT and GT\textsubscript{BTS}.
On the homophilic datasets, these are only low frequencies, while on Chameleon and Squirrel they include both ends of the spectrum.

As in \cref{fig:attn_matrices}, the attention matrices are from the first head of the last layer of each model (see \cref{app:full_attn_matrices} for all layers and heads on Chameleon and Computers).
We show the attention matrix between all nodes, and also between only the test nodes, whose labels are not used for training or for selecting the eigenvectors.
In all attention matrices, values are multiplied by the number of nodes $n$, so that 1 is uniform attention.
Each dataset and model has its own color range, shown by the color bar.
From the figures, we can see that on most datasets, GT\textsubscript{BTS} exhibits a clearer class-wise block structure (\cref{sec:optimal_attn}) than GT.

\section{Full Attention Matrices}
\label{app:full_attn_matrices}
\begin{figure}[h]
    \centering
    \includegraphics[width=\textwidth]{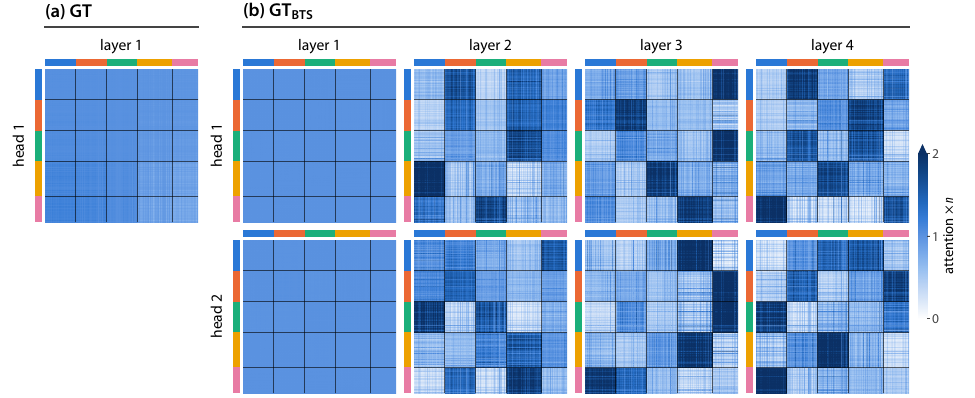}
    \caption{Attention matrices from all layers and heads of (a) GT and (b) GT\textsubscript{BTS} on Chameleon, with nodes sorted by class.}
    \label{fig:fullattn-chameleon}
\end{figure}

\begin{figure}[h!]
    \centering
    \includegraphics[width=\textwidth]{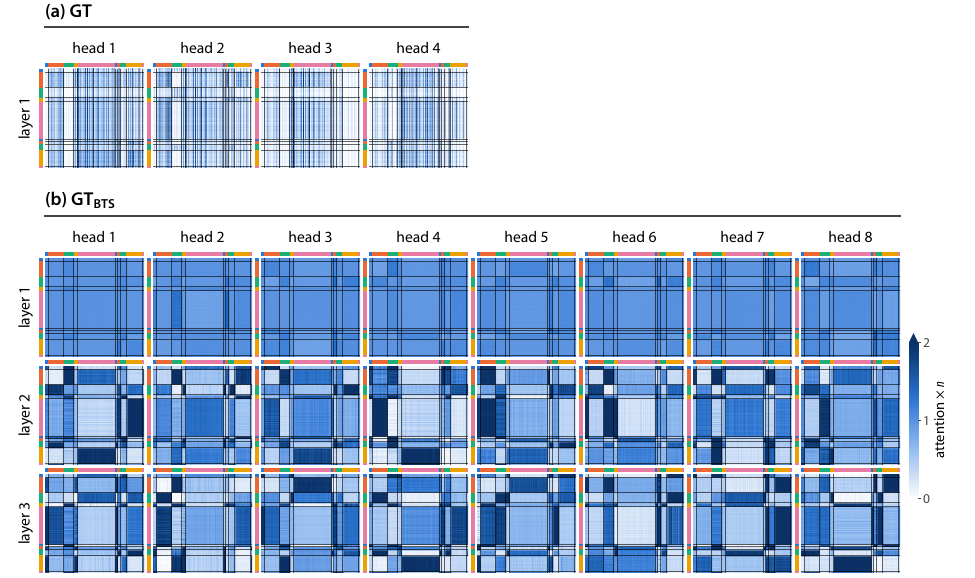}
    \caption{Attention matrices from all layers and heads of (a) GT and (b) GT\textsubscript{BTS} on Computers, with nodes sorted by class.}
    \label{fig:fullattn-computers}
\end{figure}

We present learned attention matrices from {\itshape all} layers and heads in GT and GT\textsubscript{BTS} on Chameleon (\cref{fig:fullattn-chameleon}) and Computers (\cref{fig:fullattn-computers}), extending the plots in \cref{fig:attn_matrices}, which only considered the first head of the last layer of each model.
The numbers of layers and heads are different in each case, as they were chosen independently through hyperparameter sweeps (which we describe in Appendix~\ref{app:hp_spaces}).
All models have the best validation performance in their respective hyperparameter sweeps. 

From the figures, we can see that the different layers and heads in GT\textsubscript{BTS} variants exhibit clear block structure, and also that intra-class clustering and inter-class separation can be distributed across heads and layers. In contrast, vanilla GT typically shows much weaker block structure.

\end{document}